\documentclass[11pt]{article}

\usepackage[preprint]{acl}
\usepackage{booktabs}
\usepackage{placeins}
\usepackage{float}
\usepackage{times}
\usepackage{latexsym}
\usepackage{booktabs}
\usepackage{algorithm}
\usepackage{algpseudocode}
\usepackage{xcolor}
\newcommand{\BestVal}[1]{\textcolor{red}{\textbf{#1}}}
\newcommand{\SecondVal}[1]{\textcolor{blue}{\underline{#1}}}
\usepackage{amsmath}
\usepackage[T1]{fontenc}
\usepackage[most]{tcolorbox}
\usepackage{amsmath}
\usepackage{amssymb}
\usepackage[utf8]{inputenc}
\usepackage{multirow}
\usepackage{float}
\usepackage[table]{xcolor}
\usepackage{tabularx}
\usepackage{colortbl}
\definecolor{highlightrow}{RGB}{250,239,237}
\usepackage{microtype}
\usepackage{stfloats}
\usepackage{inconsolata}
\newcommand{\best}[1]{\textcolor{red}{\textbf{#1}}}
\usepackage{graphicx}
\usepackage{booktabs}
\usepackage{multirow}
\usepackage{graphicx}
\usepackage[table]{xcolor}
\usepackage{capt-of}

\definecolor{gainred}{RGB}{255,95,95}
\definecolor{lossblue}{RGB}{105,115,255}

\newcommand{\gain}[2]{\cellcolor{gainred!#1}#2\%}
\newcommand{\loss}[2]{\cellcolor{lossblue!#1}#2\%}
\title{ReMaTS: Residual Learning with History-Matched Difference Supervision for Text-Enhanced Time Series Forecasting}

\author{
    \textbf{Tu Lin\textsuperscript{*}},
    \textbf{Zixian Lin\textsuperscript{*\textdaggerdbl}},
    \textbf{Xiaoyu Sun},
    \textbf{Jingyao Guan}, \\
    \textbf{Xiang Tan},
    \textbf{Yue Yan},
    \textbf{Huiping Zhuang\textsuperscript{\textdagger}} \\[3pt]
    South China University of Technology \\[2pt]
    {\small
    \textsuperscript{*}Equal contribution.
    \quad
    \textsuperscript{\textdaggerdbl}Project leader.
    \quad
    \textsuperscript{\textdagger}Corresponding author.} \\[2pt]
    {\small\texttt{202621062928@mail.scut.edu.cn}
    \quad
    \texttt{202430461004@mail.scut.edu.cn}}
}

\begin{document}
\maketitle
\begin{abstract}
\begin{tcolorbox}[
    colback=blue!4,
    colframe=blue!4,
    boxrule=0pt,
    arc=2mm,
    boxsep=0pt,
    left=5pt,
    right=5pt,
    top=5pt,
    bottom=5pt
]

Time series forecasting supports decision-making in domains such as energy and transportation, yet historical numerical values alone often miss external events, motivating the use of news and reports. Although existing text-enhanced methods incorporate such cues, lower forecasting error does not guarantee effective use of the text. In joint training, the numerical branch may dominate optimization and keep changing the errors left for the text branch to correct, while per-example losses do not supervise correction differences under similar histories. To address these issues, we propose \textbf{ReMaTS}, which trains text experts to predict the fixed residual between the ground-truth future and the base forecast, giving them a stable learning target while freezing the numerical backbone. Beyond per-example residual supervision, \textbf{ReMaTS} pairs training examples with similar numerical histories, retains the closest 25\% (Match25), and supervises their correction differences without adding retrieval cost at inference. Moreover, it learns separate corrections from report and search texts and uses a dynamic router to adaptively combine them with the base forecast. Across nine Time-MMD domains, \textbf{ReMaTS} ranks first in 15 of 18 domain-metric combinations, reducing MSE by 4.10\%, 8.96\% and 11.96\% over VoT in Environment, Economy and Agriculture, respectively.
\end{tcolorbox}
\end{abstract}

\section{Introduction}

\begin{figure*}[t]
  \centering
  \includegraphics[width=1.0\textwidth]{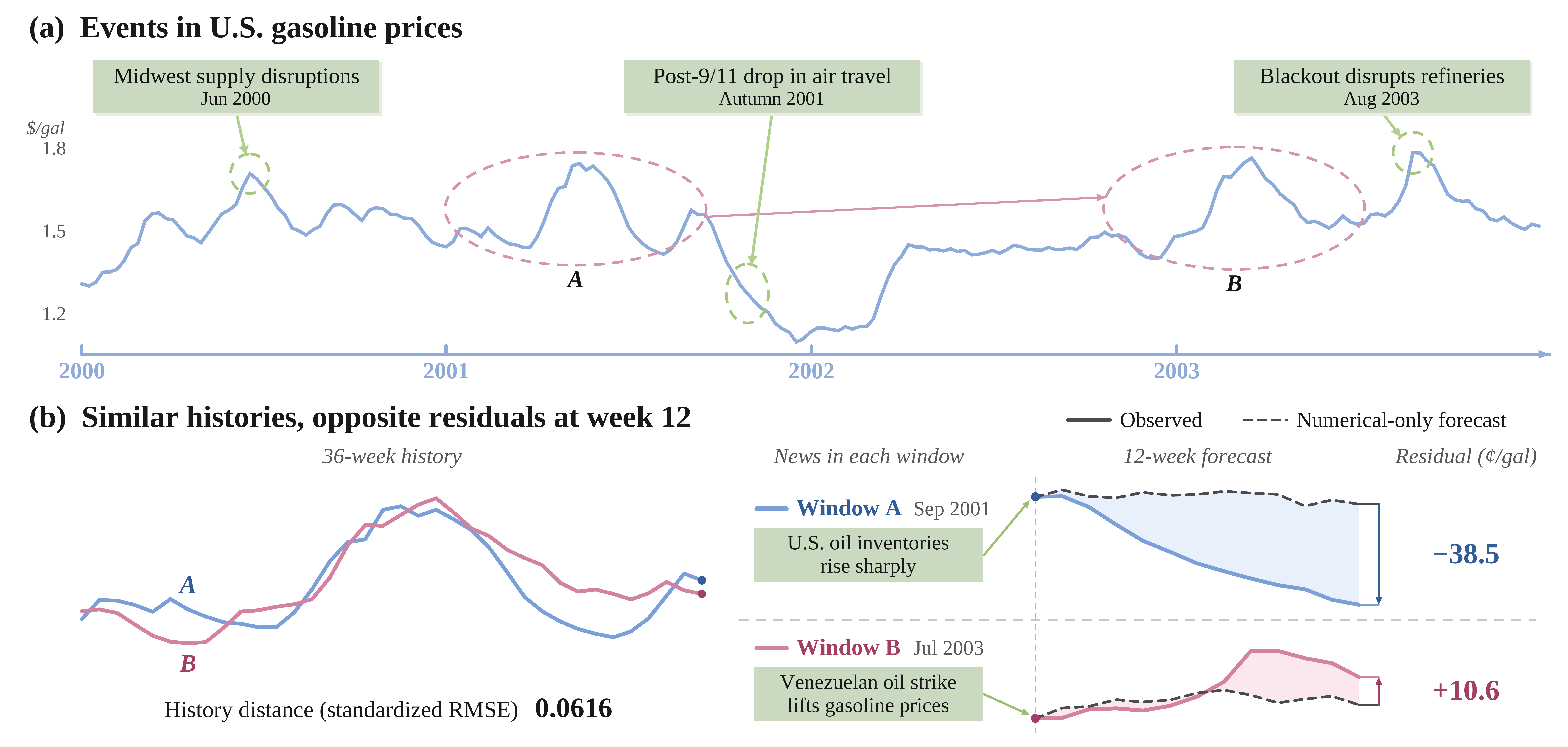}
  \caption{The impact of external events on time series and differences in forecast residuals under similar histories. (a) U.S. gasoline prices exhibit temporal patterns but also fluctuate markedly around external events. (b) Two series with similar historical trajectories exhibit future residuals in opposite directions under a numerical-only forecaster.}
  \label{fig:motivation}
\end{figure*}

Time series forecasting plays an important role in energy scheduling, traffic management, and economic decision-making \citep{qiu2026channelsurvey}. Recent deep learning models, such as PatchTST \citep{patchtst} and iTransformer \citep{itransformer}, have achieved substantial progress by capturing temporal patterns and cross-variable dependencies from historical observations. However, real-world dynamics are frequently shaped by external events \citep{wang2025chattime,ge2026eventtsf}. As illustrated in Figure~\ref{fig:motivation}(a), U.S. gasoline prices fluctuate sharply around supply disruptions and demand shifts, yet such signals are difficult to infer promptly from historical numerical values alone. Incorporating textual sources, such as news and reports, is therefore essential for supplying complementary cues that overcome the information limitations of numerical-only forecasting \citep{mou2025mmitransformer,koval2025multimodal}.


To leverage such external information, existing studies broadly follow three paradigms: \textit{cross-modal fusion}, which aligns textual representations with numerical series~\citep{tgforecaster,tats}; \textit{event reasoning}, which uses language models to infer event impacts~\citep{newsforecast,vot,prose}; and \textit{supervision design}, which introduces residual-oriented objectives to strengthen text learning~\citep{restts,ctrl}. However, reducing overall forecasting error does not necessarily indicate that a model effectively exploits the textual content \citep{zhou2026contextrouting}. Recent research has found that replacing or shuffling input text in existing multimodal forecasters often yields only limited changes in performance \citep{sridhar}. This finding highlights the need for a well-defined learning objective and targeted supervision for the textual branch. Accordingly, this paper investigates two related questions: \textbf{how can text stably learn what numerical forecasts leave unexplained, and how can contrasting examples with similar histories provide more targeted supervision for text-based corrections?}


These two questions correspond to the learning target and supervision signal for the textual branch, respectively. First, in end-to-end multimodal forecasting, the numerical branch can largely handle the forecasting task from historical patterns \citep{zhang2026multimodality} and may dominate optimization, hindering the textual branch from acquiring a clear role in learning incremental information. Moreover, when the numerical and textual branches are updated jointly, the forecast errors left for the textual branch to correct keep changing, which makes correction learning harder to stabilize across training steps. Second, conventional per-example losses optimize each instance independently and do not explicitly supervise the differences in corrections required by examples with similar histories. As shown in Figure~\ref{fig:motivation}(b), two gasoline-price series with similar historical trajectories exhibit future residuals in opposite directions, illustrating that similar numerical histories can demand different corrections when driven by external events.


To address these issues, we propose \textbf{ReMaTS}, a text-enhanced time series forecasting framework that combines residual learning on a frozen numerical backbone with history-matched difference supervision. First, we independently train and freeze a numerical backbone iTransformer, and then combine its fixed numerical state with centered text representations to learn the residual between the ground-truth future and the base forecast. This gives the textual branch a clear and stable target for learning incremental information. Second, we construct candidate pairs based on numerical-history similarity, retain the closest 25\% (Match25), and introduce a matched-difference loss alongside per-example residual supervision. This loss directly constrains the differences between the corrections required by examples with similar histories, so the model learns both how to correct each example and the relationship between the corrections needed by different examples. Finally, we model report and search texts separately and use a lightweight dynamic router to combine the base numerical forecast with corrections from each text source. 


Our main contributions are as follows:
\begin{itemize}
    \item We propose \textbf{ReMaTS}, a conditional residual-learning framework based on a frozen numerical backbone. By explicitly separating the training of numerical forecasting and text-based correction, it gives the textual branch a clear and stable target to learn incremental information missed by the base forecast.
    \item We introduce history-matched difference supervision to explicitly supervise the differences between the corrections required by examples with similar numerical histories. These pairs are constructed during training, requiring no event annotations and adding no retrieval cost at inference time.
    \item We evaluate \textbf{ReMaTS} across nine Time-MMD domains, ranking first in 15 of 18 metrics—including 4.10\%, 8.96\%, and 11.96\% MSE reductions over VoT in Environment, Economy, and Agriculture, respectively. Further ablation and diagnostic experiments confirm the essential roles of residual learning, history-matched difference supervision, and accurate sample--text alignment.

\end{itemize}





\section{Related Work}
\label{sec:related-work}

\subsection{Text-Enhanced Time Series Forecasting}

Time series forecasting methods represented by PatchTST \citep{patchtst} and iTransformer \citep{itransformer} mainly learn temporal patterns from historical numerical values, but exogenous factors such as external events cannot always be inferred directly from numerical observations \citep{huangcompetition,pengbalanced}. Researchers have therefore increasingly incorporated text as an auxiliary modality for forecasting \citep{bai2024newsload,xu2018stockmovement,liu2025dpgpt4mts}. 

TGForecaster \citep{tgforecaster} fuses textual cues with numerical representations through cross-attention, while From News to Forecast \citep{newsforecast} uses language models to select news and reason about the effects of events. TaTS \citep{tats} further treats time-aligned text as auxiliary temporal variables, and VoT \citep{vot} integrates both modalities through event-driven reasoning and multi-level alignment. More recently, TESS \citep{tess} converts text into quantifiable temporal semantic cues, while PROSE \citep{prose} enhances the utility of language through prediction-driven semantic learning. 

Meanwhile, benchmarks such as Time-MMD \citep{timemmd}, TimesX \citep{timesx}, and Context is Key \citep{williams2025contextiskey} have advanced multimodal forecasting evaluation under varied settings. While these studies have made notable progress in text representation, semantic reasoning, and modality fusion, they also underscore the ongoing challenge of effectively training the textual branch so that textual cues contribute meaningfully to accurate forecasting.

\subsection{Learning Objectives and Similarity-Based Supervision for Time Series Forecasting}

Research on multimodal learning has shown that joint optimization can lead to competition between modalities, leaving a weaker modality insufficiently trained \citep{huangcompetition,pengbalanced}. In text-enhanced time series forecasting, \citet{sridhar} found that some models respond weakly to text perturbations, while \citet{andrews2026whendoestextinform} evaluated measures of text informativeness. To address this issue, REST-TS \citep{restts} strengthens text learning through residual-specific supervision, while CTRL \citep{ctrl} combines a frozen numerical backbone with language-model-generated control signals to correct residuals. These studies show that, beyond designing fusion structures, decoupling or restructuring modality-specific learning objectives is crucial for effective forecasting.

Historical similarity has also been leveraged to construct learning relationships and assist forecasting. SoftCLT \citep{softclt} uses time series distances to construct soft contrastive supervision, while RATL \citep{he2026ratl} uses historical residuals to correct forecasts. More recently, XMatch \citep{xmatch} matches exogenous-variable patterns to historical responses, while RACE \citep{race} extracts residual evidence from historical neighbors to correct forecasts. These methods demonstrate the value of historical matching, but they mainly use similarity for representation learning or to provide historical evidence for the current forecast.

Taken together, prior studies show that text can complement numerical histories, while residual supervision and historical similarity offer promising mechanisms to guide forecasting. Building on these insights, we train the textual branch to refine a frozen numerical forecast and leverage history-matched pairs to directly supervise relative correction differences across samples.

\section{Method}
\label{sec:method}

\subsection{Problem Formulation and Framework Overview}

Let $X_i \in \mathbb{R}^{L \times C}$ denote the past $L$ observations of $C$ variables and $D_i$ the corresponding calendar features, such as month and day of the week. We use $X_i$, $D_i$, and exogenous text available before the forecast origin to predict the next $H$ values $Y_i \in \mathbb{R}^{H}$. We divide the exogenous text into two sources, Report and Search, denoted by $\mathcal{T}_i^R$ and $\mathcal{T}_i^S$, respectively. The forecasting task is defined as
\begin{equation}
    \widehat{Y}_i
    =F(X_i,D_i,\mathcal{T}_i^R,\mathcal{T}_i^S).
    \label{eq:task}
\end{equation}
All text is available before the forecast origin, while true future values are used only for training.

\begin{figure*}[t]
  \centering
  \includegraphics[width=\textwidth]{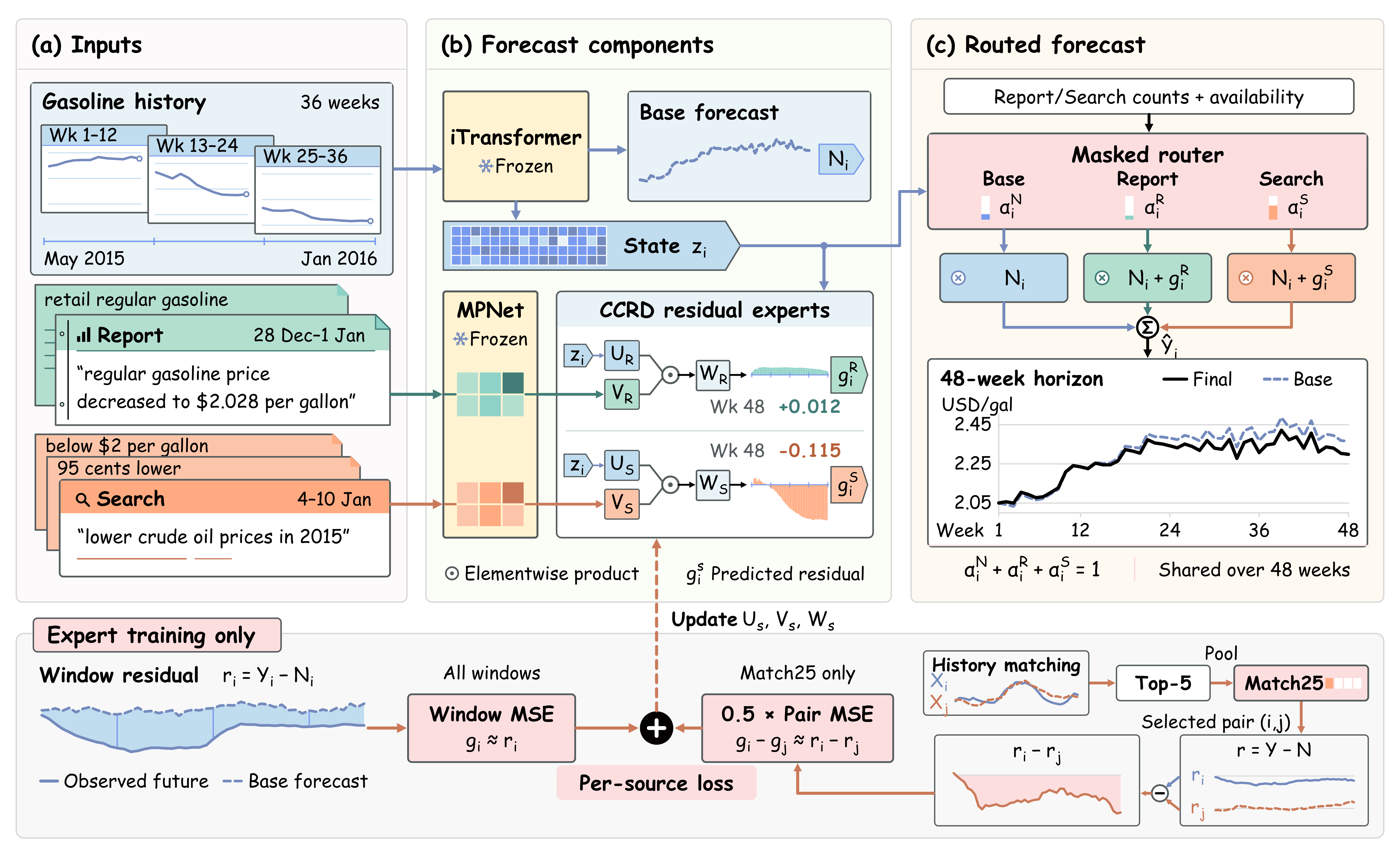}
\caption{Overview of ReMaTS. The upper part shows the forecasting pipeline comprising the frozen numerical backbone, conditional text residual experts, and dynamic router. The lower part shows numerical-history matching and residual-difference supervision during training.}
\label{fig:framework}
\end{figure*}

As shown in Figure~\ref{fig:framework}, ReMaTS learns text-conditioned corrections on top of a frozen numerical forecasting model and uses residual differences between examples with similar histories as additional supervision. The numerical backbone generates a base forecast, text experts learn incremental corrections from different sources, and a dynamic router combines them into the final forecast. During training, in addition to the per-example residual loss, we construct matches between numerical histories so that the model can directly learn different correction needs under similar histories.

\subsection{Frozen Backbone and Conditional Residual Learning}

In joint training, updates to the numerical branch change the error that text must correct. We therefore train the numerical forecaster independently and freeze it before training the text experts \citep{lau2026decoupling}. Specifically, we train the iTransformer backbone with forecasting MSE. The base forecast $N_i$ and the final encoder state $z_i$ for the target variable are given by
\begin{equation}
    (N_i,z_i)=F_{\theta}(X_i,D_i),
    \label{eq:backbone}
\end{equation}
where $\theta$ denotes the parameters of the numerical backbone. After training, we freeze $\theta$ and define the residual target as $r_i=Y_i-N_i.$

With the numerical backbone frozen, each residual target remains fixed throughout the subsequent training of the text experts. This lets the text branch focus on the errors left by the base forecast.

For each text source $s\in\{R,S\}$, we use a frozen MPNet encoder to extract semantic representations. We average and normalize the representations of texts from the same source within the same historical window, obtaining a window-level representation $e_i^{(s)}\in\mathbb{R}^{768}$. We then center it as $\widetilde e_i^{(s)}=e_i^{(s)}-\bar e_{\mathrm{train}}^{(s)}$, where $\bar e_{\mathrm{train}}^{(s)}$ is the training-set mean representation for that source.

We use a Conditional Contextual Residual Decoder (CCRD) to predict text-based corrections. It combines projected numerical states and centered text representations via elementwise multiplication \citep{kim2017hadamard}:
\begin{equation}
    g_i^{(s)}
    =W_s\left[
        (U_s z_i)\odot
        (V_s\widetilde{e}_i^{(s)})
    \right],
    \label{eq:conditional-correction}
\end{equation}
where $U_s$ and $V_s$ are the learned numerical and text projection matrices, respectively, $\odot$ denotes elementwise multiplication, and $W_s$ linearly projects the interaction representation onto an $H$-dimensional residual vector.

This structure makes the text-based correction depend on the current numerical state, so the same textual information can produce different corrections under different historical contexts. At the same time, the bias-free linear mappings ensure that the predicted correction is zero when the centered text representation is zero. The candidate forecast for source $s$ is
\begin{equation}
    C_i^{(s)}=N_i+g_i^{(s)}.
    \label{eq:candidate-forecast}
\end{equation}

\subsection{Matched-Difference Supervision}

\subsubsection{Numerical History Matching}

As shown in Figure~\ref{fig:motivation}(b), examples with similar numerical histories may still have markedly different future residuals. Based on this observation, we construct matched pairs from training examples with similar numerical histories to supervise differences in their required forecast corrections.

First, we standardize historical sequences using training-set statistics, obtaining $\widetilde{X}_i$. We define the historical distance between two windows as
\begin{equation}
    d(i,j)
    =\sqrt{
        \frac{1}{LC}
        \left\|
            \widetilde{X}_i-\widetilde{X}_j
        \right\|_F^2
    },
    \label{eq:history-distance}
\end{equation}
where $\|\cdot\|_F$ denotes the Frobenius norm. A smaller distance indicates greater similarity between the two numerical histories. To avoid overlapping time windows, we require candidate examples to satisfy
\begin{equation}
    |t_i-t_j|\geq L+H,
    \label{eq:temporal-separation}
\end{equation}
where $t_i$ and $t_j$ are the forecast origins of the two windows. For each training window, we select up to $K=5$ other windows with the most similar numerical histories that satisfy this constraint and deduplicate all candidate pairs. We then rank  all the pairs by historical distance and retain only the closest 25\%, forming the matched set $\mathcal{P}$. Here, 25\% is the proportion of candidate nearest-neighbor pairs retained. Matching uses only numerical histories and does not select neighbors based on true future values, residuals, or text information.

\subsubsection{Residual Difference Learning}

After constructing the matched set, we jointly train each text expert with a per-example residual loss and a matched-difference loss.

For source $s$, the per-example residual loss is
\begin{equation}
    \mathcal{L}_{\mathrm{pred}}^{(s)}
    =\frac{1}{|\mathcal{B}|H}
    \sum_{i\in\mathcal{B}}
    \left\|g_i^{(s)}-r_i\right\|_2^2,
    \label{eq:residual-loss}
\end{equation}

where $\mathcal{B}$ is a training batch. This loss measures the error between each example's predicted correction and its true residual. For matched pairs $(i,j)$, we introduce the difference loss

\begingroup
\small
\begin{equation}
    \mathcal{L}_{\mathrm{pair}}^{(s)}
    =\frac{1}{|\mathcal{B}_{\mathcal{P}}|H}
    \sum_{(i,j)\in\mathcal{B}_{\mathcal{P}}}
    \left\|
        \bigl(g_i^{(s)}-g_j^{(s)}\bigr)
        -(r_i-r_j)
    \right\|_2^2,
    \label{eq:pair-loss}
\end{equation}
\endgroup
where $\mathcal{B}_{\mathcal{P}}$ denotes the current batch of pairs.

Unlike the per-example loss, the pair loss directly constrains the difference between the corrections for two examples. Let $\epsilon_i^{(s)}=g_i^{(s)}-r_i$ denote the residual prediction error. Then
\begin{equation}
    \bigl(g_i^{(s)}-g_j^{(s)}\bigr)
    -(r_i-r_j)
    =\epsilon_i^{(s)}-\epsilon_j^{(s)}.
    \label{eq:pair-error}
\end{equation}
Matched differences therefore introduce no new prediction labels. Instead, they impose an additional constraint on the difference in prediction errors between examples with similar histories, encouraging the model to learn relationships between the corrections required by different examples while learning each individual residual.

For a two-window difference, the coefficient vector $(1,-1)$ has Euclidean norm $\sqrt{2}$. After normalizing it to unit length, its squared error equals half the original pairwise MSE. We therefore use the joint training objective
\begin{equation}
    \mathcal{L}^{(s)}
    =\mathcal{L}_{\mathrm{pred}}^{(s)}
    +\frac{1}{2}\mathcal{L}_{\mathrm{pair}}^{(s)}.
    \label{eq:expert-objective}
\end{equation}
The coefficient 0.5 accounts for normalizing the two-window difference vector to unit length.

By jointly optimizing these two losses, per-example supervision supports accurate residual predictions for individual windows, while matched-difference supervision further constrains relative correction errors under similar histories.

\subsection{Source-Aware Fusion}

Because different text sources may provide complementary predictive information, we train separate residual experts for Report and Search, obtaining corrections $g_i^R$ and $g_i^S$.

To adaptively combine predictions from different sources, we use a lightweight dynamic router~\citep{ni2024mole,chang2025timeimm}, described in Appendix~\ref{app:routing}. It computes fusion weights $\alpha_i^N$, $\alpha_i^R$, and $\alpha_i^S$ from the numerical state $z_i$, text counts, and source availability using a two-layer MLP with a masked softmax. The final forecast is
\begin{equation}
\begin{aligned}
    \widehat{Y}_i
    &=\alpha_i^N N_i
      +\alpha_i^R C_i^R
      +\alpha_i^S C_i^S\\
    &=N_i+\alpha_i^R g_i^R+\alpha_i^S g_i^S.
\end{aligned}
\label{eq:final-forecast}
\end{equation}
For a missing text source, we set its corresponding weight to zero and renormalize the remaining weights. When neither text source is available, the model returns the base numerical forecast directly.
In the final stage, we freeze the numerical backbone and both text experts and train only the router by minimizing the final forecasting MSE.


%

\section{Experiments}
\label{sec:experiments}

\subsection{Experimental Setup}
\label{sec:experimental-setup}

\paragraph{Datasets and evaluation.}
We evaluate our proposed method across nine diverse real-world domains from Time-MMD \citep{timemmd}, strictly following the data splits, preprocessing steps, lookback windows, and prediction horizons established in VoT \citep{vot}. Specifically, each domain is partitioned chronologically into training, validation, and test sets with a standard 70\%/10\%/20\% ratio. We use mean squared error (MSE) and mean absolute error (MAE) to evaluate forecasting performance and report the average results over four prediction horizons for each domain. The lookback windows and prediction horizons follow the evaluation protocol of VoT.

\paragraph{Baselines.}

We compare against nine competitive baselines spanning three categories. Numerical-only forecasting methods comprise PatchTST \citep{patchtst} and iTransformer \citep{itransformer}. The text-enhanced variants, denoted as iTransformer* and RaFT*, integrate Time-MMD textual information into their respective numerical backbones \citep{timemmd,raft,vot}. The remaining multimodal methods include GPT4MTS \citep{jia2024gpt4mts}, TaTS \citep{tats}, Time-VLM \citep{timevlm}, CALF \citep{calf}, and VoT \citep{vot}. While these citations refer to the original works, all baseline scores in Table~\ref{tab:main-results} are sourced directly from the results reported in VoT~\citep{vot}.

\paragraph{Implementation details.}
We adopt iTransformer \citep{itransformer} as the numerical backbone and extract textual representations with a frozen MPNet encoder \citep{mpnet}. The domain-specific lookback lengths and prediction horizons are detailed in the Appendix, with results for each domain averaged over its four prediction horizons. 

\subsection{Main Results}
\label{sec:main-results}

\begin{table*}[t]
\centering
\caption{Average forecasting results over four prediction horizons on nine
Time-MMD domains. Baseline results are taken from VoT under
the same evaluation protocol. An asterisk denotes text integration through
the Time-MMD framework. \textcolor{red}{Red}: best;
\textcolor{blue}{blue}: second best. Lower is better.}
\label{tab:main-results}
\resizebox{\textwidth}{!}{%
\begin{tabular}{@{}l|*{9}{cc|}cc@{}}
\hline
Models
& \multicolumn{2}{c|}{ReMaTS}
& \multicolumn{2}{c|}{VoT}
& \multicolumn{2}{c|}{TaTS}
& \multicolumn{2}{c|}{GPT4MTS}
& \multicolumn{2}{c|}{Time-VLM}
& \multicolumn{2}{c|}{CALF}
& \multicolumn{2}{c|}{PatchTST}
& \multicolumn{2}{c|}{iTransformer}
& \multicolumn{2}{c|}{iTransformer*}
& \multicolumn{2}{c}{RaFT*} \\
Metrics
& MSE & MAE & MSE & MAE & MSE & MAE & MSE & MAE
& MSE & MAE & MSE & MAE & MSE & MAE & MSE & MAE
& MSE & MAE & MSE & MAE \\
\hline
Agriculture
& \BestVal{0.184} & \BestVal{0.289}
& \SecondVal{0.209} & 0.302
& 0.215 & 0.301
& 0.225 & \SecondVal{0.298}
& 0.238 & 0.303
& 0.250 & 0.315
& 0.228 & 0.303
& 0.220 & 0.308
& 0.229 & 0.310
& 0.246 & 0.333 \\
\hline
Climate
& \BestVal{1.022} & \BestVal{0.813}
& \SecondVal{1.078} & \SecondVal{0.840}
& 1.180 & 0.887
& 1.182 & 0.889
& 1.195 & 0.899
& 1.286 & 0.922
& 1.184 & 0.888
& 1.135 & 0.865
& 1.117 & 0.858
& 1.342 & 0.944 \\
\hline
Economy
& \BestVal{0.183} & \BestVal{0.333}
& \SecondVal{0.201} & \SecondVal{0.353}
& 0.215 & 0.368
& 0.208 & 0.363
& 0.229 & 0.384
& 0.207 & 0.357
& 0.210 & 0.363
& 0.222 & 0.378
& 0.213 & 0.367
& 0.275 & 0.420 \\
\hline
Energy
& \BestVal{0.216} & \BestVal{0.336}
& \SecondVal{0.222} & \SecondVal{0.343}
& 0.255 & 0.368
& 0.262 & 0.380
& 0.260 & 0.374
& 0.244 & 0.365
& 0.250 & 0.363
& 0.269 & 0.382
& 0.265 & 0.383
& 0.246 & 0.360 \\
\hline
Environment
& \BestVal{0.257} & \BestVal{0.367}
& \SecondVal{0.268} & \SecondVal{0.380}
& 0.319 & 0.396
& 0.323 & 0.400
& 0.320 & 0.398
& 0.325 & 0.387
& 0.317 & 0.395
& 0.276 & 0.386
& 0.278 & 0.390
& 0.337 & 0.422 \\
\hline
Health
& \BestVal{1.175} & \SecondVal{0.749}
& \SecondVal{1.205} & \BestVal{0.714}
& 1.356 & 0.767
& 1.464 & 0.799
& 1.490 & 0.835
& 1.491 & 0.775
& 1.432 & 0.804
& 1.519 & 0.833
& 1.713 & 0.915
& 1.788 & 0.963 \\
\hline
Security
& \BestVal{67.644} & \BestVal{3.796}
& \SecondVal{70.117} & \SecondVal{3.937}
& 72.406 & 4.097
& 71.487 & 4.068
& 73.731 & 4.182
& 76.376 & 4.300
& 72.027 & 4.062
& 75.042 & 4.217
& 74.032 & 4.154
& 76.587 & 4.448 \\
\hline
SocialGood
& 0.910 & 0.434
& \BestVal{0.804} & \BestVal{0.389}
& 0.918 & 0.428
& 0.920 & 0.450
& \SecondVal{0.869} & 0.444
& 0.906 & \SecondVal{0.401}
& 0.944 & 0.475
& 0.961 & 0.463
& 1.027 & 0.515
& 0.970 & 0.477 \\
\hline
Traffic
& \BestVal{0.157} & \BestVal{0.215}
& \SecondVal{0.169} & \SecondVal{0.232}
& 0.179 & 0.238
& 0.203 & 0.261
& 0.217 & 0.320
& 0.222 & 0.293
& 0.176 & 0.234
& 0.184 & 0.238
& 0.184 & 0.237
& 0.300 & 0.394 \\
\hline
1st Count
& \BestVal{8} & \BestVal{7}
& 1 & 2
& 0 & 0
& 0 & 0
& 0 & 0
& 0 & 0
& 0 & 0
& 0 & 0
& 0 & 0
& 0 & 0 \\
\hline
\end{tabular}%
}
\end{table*}

Table~\ref{tab:main-results} compares our method against nine baselines
across nine domains. Our method achieves the best performance on
\textbf{15 of the 18 domain--metric combinations}, ranking first in MSE
on eight domains and in MAE on seven domains.
Compared with VoT, the strongest existing baseline overall, our method consistently yields lower forecasting errors across the vast majority of domains.
Furthermore, it outperforms both numerical-only iTransformer and its text-enhanced variant iTransformer* in terms of MSE and MAE across nine domains. Further experiments with six alternative backbones demonstrate
the effectiveness of ReMaTS across diverse forecasting
architectures (Appendix~\ref{sec:backbone_generalization}).

\subsection{Model Analysis}
\label{sec:model-analysis}

To examine the two core designs across different temporal resolutions,
we select Agriculture, Energy, and Environment as representative
monthly, weekly, and daily datasets, respectively.
Their sampling frequencies follow the Time-MMD benchmark specification \citep{timemmd}.

\subsubsection{Effects of Residual Learning and Matched-Difference Supervision}
\label{sec:ablation}

We evaluate four configurations to isolate the effects of residual learning and matched-difference supervision. Following standard multimodal paradigms \citep{timemmd,tgforecaster}, \textbf{E2E} jointly trains both branches end-to-end on the final forecasting objective, whereas \textbf{E2E+Match25} adds matched-difference supervision to history-matched paired samples. Conversely, \textbf{Residual} freezes the numerical backbone and trains the textual branch solely via per-window residual loss, while \textbf{Full} integrates both residual learning and matched-difference supervision. 

\begin{table}[t]
\centering
\caption{Cross ablation of residual learning and matched-difference
supervision. Agriculture, Energy, and Environment represent monthly,
weekly, and daily datasets, respectively. Boldface indicates the
best result.}
\label{tab:ablation}
\renewcommand{\arraystretch}{1.15}
\resizebox{\columnwidth}{!}{%
\begin{tabular}{l*{6}{c}}
\toprule
\raisebox{-1.8ex}[0pt][0pt]{\textbf{Method}}
& \multicolumn{2}{c}{\textbf{Agriculture}}
& \multicolumn{2}{c}{\textbf{Energy}}
& \multicolumn{2}{c}{\textbf{Environment}} \\
\cmidrule(lr){2-3}
\cmidrule(lr){4-5}
\cmidrule(lr){6-7}
& MSE & MAE & MSE & MAE & MSE & MAE \\
\midrule
E2E
& 0.217 & 0.300
& 0.250 & 0.358
& 0.279 & 0.388 \\
E2E+Match25
& 0.202 & 0.300
& 0.232 & 0.352
& 0.269 & 0.384 \\
Residual
& 0.212 & 0.299
& 0.236 & 0.354
& 0.271 & 0.385 \\
\midrule
\rowcolor{highlightrow}
\textbf{Full}
& \textbf{0.184} & \textbf{0.289}
& \textbf{0.216} & \textbf{0.336}
& \textbf{0.257} & \textbf{0.367} \\
\bottomrule
\end{tabular}%
}
\vspace{-12pt}
\end{table}

Both components yield consistent improvements across all three representative domains. First, \textbf{Residual} outperforms \textbf{E2E} without pairwise supervision, and \textbf{Full} outperforms \textbf{E2E+Match25} in both MSE and MAE across all three domains. A fixed residual target can help the model make fuller use of textual information to determine the direction and magnitude of forecast corrections. Second, adding matched-difference supervision beyond per-window residual supervision brings clear further gains, with \textbf{Full} reducing MSE over \textbf{Residual} by roughly 13\%, 8\%, and 5\% on Agriculture, Energy, and Environment, respectively, while also lowering MAE across all three domains. Similarly, \textbf{E2E+Match25} reduces MSE over \textbf{E2E} in every domain, indicating that contrasting similar histories is effective regardless of whether the numerical backbone is frozen. Overall, \textbf{Full} ranks first across all six domain--metric combinations, confirming their complementary roles: residual targets clarify what the textual branch should learn, while matched-difference supervision sharpens relative correction differences across similar histories.

\subsubsection{Effects of Historical Pairing and Correct Text Correspondence}
\label{sec:pair-text-diagnostics}

We further examine whether the gains from matched-difference supervision rely on historical similarity and whether the model genuinely depends on accurate numerical--text correspondence. \textbf{Random Pairs} retains residual learning, the difference objective, and original text, but replaces similarity-based pairing with random pairing. For \textbf{Shuffled Text}, we shuffle the correspondence between numerical windows and texts and retrain it.



As shown in Table~\ref{tab:pairing_text}, disrupting the numerical--text alignment under \textbf{Shuffled Text} degrades both MSE and MAE across all three domains.
Although the model architecture and text inputs remain unchanged, breaking sample-level correspondence prevents the textual branch from learning meaningful corrections.
This confirms that \textbf{merely incorporating a textual branch is not enough; the model requires texts properly aligned with each window to learn targeted residual corrections}.

Building on valid text alignment, we further examine the role of sample pairing.
Replacing similarity-based pairing with random pairing under \textbf{Random Pairs} substantially degrades performance across all three domains: MSE rises from 0.184, 0.216, and 0.257 to 0.216, 0.241, and 0.266 on Agriculture, Energy, and Environment, respectively, accompanied by consistent increases in MAE. This indicates that adding a difference loss alone is insufficient to match the full model and that \textbf{selecting samples with comparable numerical histories is essential}.
Together, these results confirm that the gains stem from genuine cross-modal synergy: texts must be accurately aligned with their corresponding windows, while numerical histories anchor comparable pairs for difference supervision.

\begin{table}[t]
\centering
\caption{Effects of historical pairing and numerical--text correspondence across three representative domains. Boldface indicates the best result.}
\label{tab:pairing_text}
\renewcommand{\arraystretch}{1.15}
\resizebox{\columnwidth}{!}{%
\begin{tabular}{lcccccc}
\toprule
\raisebox{-1.8ex}[0pt][0pt]{\textbf{Method}} & \multicolumn{2}{c}{\textbf{Agriculture}} & \multicolumn{2}{c}{\textbf{Energy}} & \multicolumn{2}{c}{\textbf{Environment}} \\
\cmidrule(lr){2-3} \cmidrule(lr){4-5} \cmidrule(lr){6-7}
 & MSE & MAE & MSE & MAE & MSE & MAE \\
\midrule
Shuffled Text & 0.220 & 0.302 & 0.251 & 0.361 & 0.276 & 0.386 \\
Random Pairs  & 0.216 & 0.300 & 0.241 & 0.356 & 0.266 & 0.375 \\
\rowcolor{highlightrow}
\midrule
\textbf{Full} & \textbf{0.184} & \textbf{0.289} & \textbf{0.216} & \textbf{0.336} & \textbf{0.257} & \textbf{0.367} \\
\bottomrule
\end{tabular}%
}
\vspace{-12pt}
\end{table}

\subsubsection{Effects of Source-Specific Experts and Adaptive Routing}

Under the same frozen backbone and matched-difference supervision, \textbf{No Router} merges Report and Search into one expert, \textbf{Static Router} uses separate experts with fixed weights, and \textbf{Dynamic Router} adapts weights per window. In Table~\ref{tab:router_ablation}, \textbf{Dynamic Router} achieves the lowest MSE and MAE across all three domains, suggesting that each source's predictive value varies across windows. Separate experts learn source-specific corrections, which the router weights based on numerical context and text availability. Full results appear in Appendix~\ref{app:routing}, Table~\ref{tab:full_routing}.

\begin{table}[!h]
\vspace{-4pt}
\centering
\caption{Routing ablation across three representative domains with monthly, weekly, and daily data. Boldface indicates the best result.}
\label{tab:router_ablation}
\renewcommand{\arraystretch}{1.15}
\resizebox{\columnwidth}{!}{%
\begin{tabular}{lcccccc}
\toprule
\raisebox{-1.8ex}[0pt][0pt]{\textbf{Method}}
& \multicolumn{2}{c}{\textbf{Agriculture}}
& \multicolumn{2}{c}{\textbf{Energy}}
& \multicolumn{2}{c}{\textbf{Environment}} \\
\cmidrule(lr){2-3}
\cmidrule(lr){4-5}
\cmidrule(lr){6-7}
& MSE & MAE & MSE & MAE & MSE & MAE \\
\midrule
No Router
& 0.192 & 0.294 & 0.225 & 0.347 & 0.262 & 0.370 \\
Static Router
& 0.185 & 0.290 & 0.225 & 0.345 & 0.260 & 0.369 \\
\midrule
\rowcolor{highlightrow}
\textbf{Dynamic Router}
& \textbf{0.184} & \textbf{0.289}
& \textbf{0.216} & \textbf{0.336}
& \textbf{0.257} & \textbf{0.367} \\
\bottomrule
\end{tabular}%
}
\vspace{-10pt}
\end{table}

\subsection{Sensitivity to the Matching Ratio}
\label{sec:matching-sensitivity}


We vary the proportion of retained nearest-neighbor candidate pairs over $q\in\{10\%,25\%,50\%,75\%,100\%\}$ while keeping all other training settings fixed. Each configuration selects pairs from the same candidate pool ranked by historical distance, where Match100 retains all eligible candidate pairs. To aggregate results across domains with different error scales, we first compute each domain's MSE relative to Match100 and then take the geometric mean over the nine domains:

\begingroup
\small
\begin{equation}
R_{d,q} = \frac{\mathrm{MSE}_{d,q}}{\mathrm{MSE}_{d,100\%}}, 
\quad G_q = \left(\prod_{d=1}^{9} R_{d,q}\right)^{1/9}.
\label{eq:relative-mse}
\end{equation}
\endgroup

\begin{figure}[t]
\centering
  \includegraphics[width=\columnwidth]{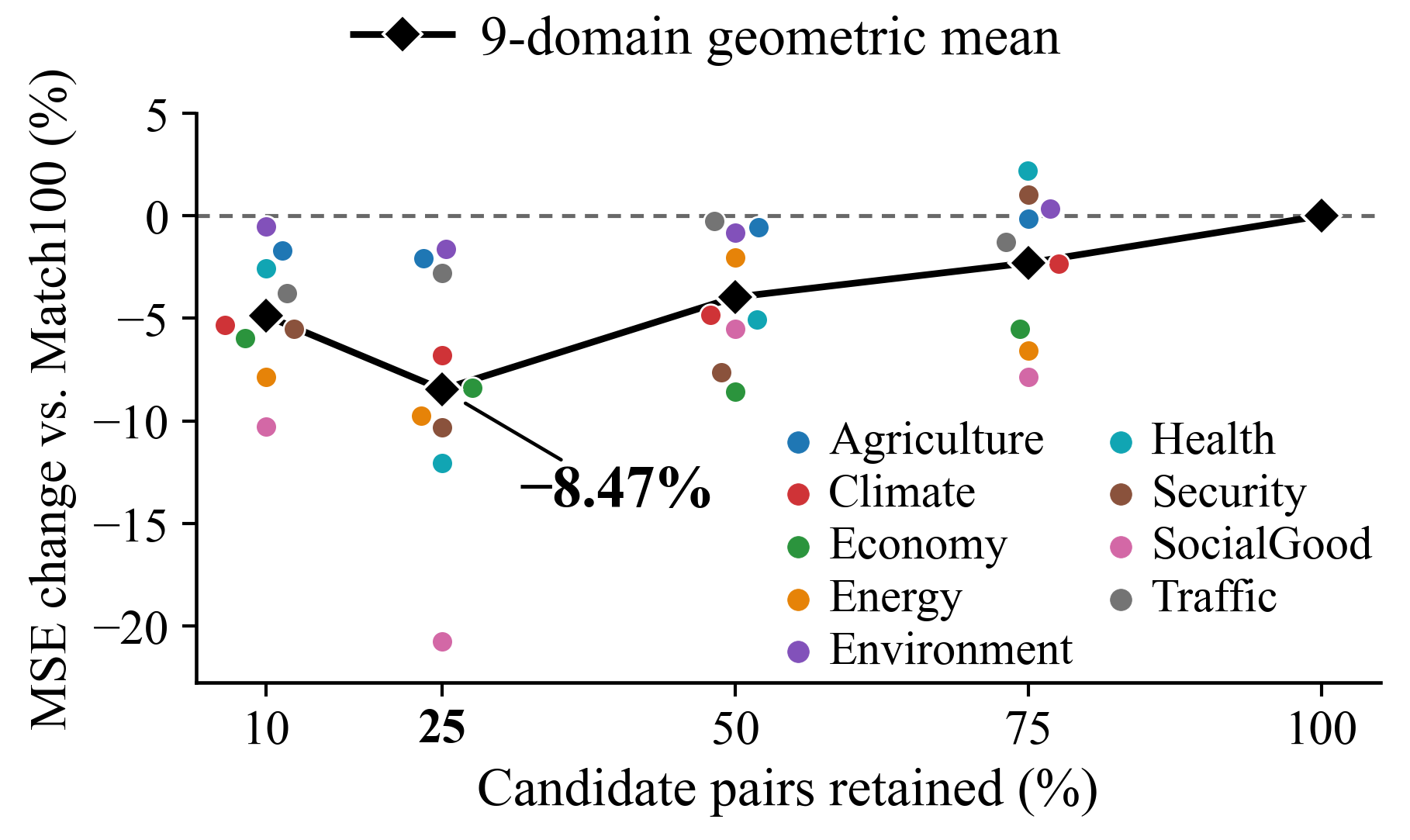}
\caption{Effect of the candidate-pair retention ratio on forecasting error. Colored dots represent the results for the nine domains; diamonds and the connecting line show the change in the geometric mean of relative MSE. Negative values indicate lower error than Match100.}
\label{fig:matching-sensitivity}
\end{figure}

Here, $d$ indexes domains, and $G_q<1$ indicates an overall improvement over Match100. The percentage change shown in the figure is $(G_q-1)\times 100\%$. As shown in Figure~\ref{fig:matching-sensitivity}, Match25 achieves the best overall performance, reducing the geometric mean of relative MSE across the nine domains by \textbf{8.47\%} over Match100. Specifically, it achieves the lowest MSE in seven of the nine domains and ranks second in the remaining two. By comparison, Match10, Match50, and Match75 reduce the geometric mean error relative to Match100 by 4.88\%, 3.96\%, and 2.29\%, respectively.

This non-monotonic trend reflects a fundamental trade-off between the  quantity and quality of matched pairs. Match10 provides too few pairs to learn correction differences adequately. At retention ratios of 50\% and above, weaker historical similarity makes paired corrections less comparable. Match25 balances training coverage with historical comparability by favoring better-matched pairs.

\subsection{Generalization Across Backbones}
\label{sec:backbones}

To verify that ReMaTS does not rely on iTransformer, we replace the numerical backbone with alternative forecasting architectures and compare against their numerical-only counterparts. Table~\ref{tab:backbone_main} reports results for three representative architectures---PatchTST, DLinear, and Informer---across the Agriculture, Energy, and Environment domains. Across all three backbones and temporal resolutions, ReMaTS consistently outperforms the numerical-only backbones in both MSE and MAE. Full results across all six backbones and nine domains (Appendix~\ref{sec:backbone_generalization}, Table~\ref{tab:backbone_generalization}) further show that ReMaTS reduces MSE in 50 of 54 combinations and MAE in 47 of 54 relative to the stronger baseline, confirming that our framework generalizes broadly across forecasting architectures.

\begin{table}[H]
\centering
\caption{Backbone generalization on three datasets. Boldface indicates the best result per backbone.}
\label{tab:backbone_main}
\setlength{\tabcolsep}{3.5pt}
\resizebox{\columnwidth}{!}{%
\begin{tabular}{l*{6}{c}}
\toprule
\raisebox{-1.8ex}[0pt][0pt]{\textbf{Method}}
& \multicolumn{2}{c}{\textbf{Agriculture}}
& \multicolumn{2}{c}{\textbf{Energy}}
& \multicolumn{2}{c}{\textbf{Environment}} \\
\cmidrule(lr){2-3}
\cmidrule(lr){4-5}
\cmidrule(lr){6-7}
& MSE & MAE & MSE & MAE & MSE & MAE \\
\midrule
PatchTST & 0.226 & 0.301 & 0.253 & 0.357 & 0.321 & 0.401 \\
\rowcolor{highlightrow}
\textbf{+ ReMaTS} & \textbf{0.205} & \textbf{0.298} & \textbf{0.244} & \textbf{0.350} & \textbf{0.313} & \textbf{0.395} \\
\midrule
DLinear & 1.773 & 0.957 & 0.263 & 0.365 & 0.518 & 0.608 \\
\rowcolor{highlightrow}
\textbf{+ ReMaTS} & \textbf{0.437} & \textbf{0.458} & \textbf{0.240} & \textbf{0.352} & \textbf{0.394} & \textbf{0.503} \\
\midrule
Informer & 3.161 & 1.310 & 0.302 & 0.411 & 0.397 & 0.502 \\
\rowcolor{highlightrow}
\textbf{+ ReMaTS} & \textbf{2.750} & \textbf{1.179} & \textbf{0.290} & \textbf{0.400} & \textbf{0.388} & \textbf{0.497} \\
\bottomrule
\end{tabular}%
}
\vspace{-8pt}
\end{table}
\section{Conclusion}
\label{sec:conclusion}

Joint training leaves the textual branch without a stable residual target, while per-sample supervision overlooks differences in the corrections needed for samples with similar numerical histories. We therefore propose \textbf{ReMaTS}, a text-enhanced time series forecasting framework that combines a frozen numerical backbone with matched-difference supervision. ReMaTS uses the residual of a fixed base forecast as the learning target for specialized text experts and directly supervises correction differences between samples paired by their historical similarity. A dynamic router further aggregates predictions from both report and search texts. Across all nine Time-MMD domains, ReMaTS achieves the best performance on 15 of the 18 evaluation metrics. Further ablation, random-pairing, and shuffled-text experiments confirm the essential roles of a stable residual target, similarity-based pairing, and accurate sample--text alignment in driving these substantial empirical forecasting gains.

\section*{Limitations}

ReMaTS relies on report or search text that is available before the forecast origin and relevant to the prediction target. When text is scarce, noisy, or inaccurately aligned in time, it may provide less incremental information. When text is unavailable, the model can still make predictions using the numerical backbone.

In addition, matched-difference supervision constructs sample pairs based only on the similarity of their numerical histories. Similar historical trajectories do not guarantee that the future will be affected by the same external factors. Thus, when historical patterns are sparse or external events change rapidly, some pairs may not be sufficiently comparable. Future work could explore selecting matched samples
adaptively according to the characteristics of each domain.


\bibliography{custom}

@inproceedings{patchtst,
  title = {A Time Series Is Worth 64 Words: Long-Term Forecasting with Transformers},
  author = {Yuqi Nie and Nam H. Nguyen and Phanwadee Sinthong and Jayant Kalagnanam},
  year = {2023},
  booktitle = {International Conference on Learning Representations},
  url = {https://openreview.net/forum?id=Jbdc0vTOcol}
}

@inproceedings{itransformer,
  title = {{iTransformer}: Inverted Transformers Are Effective for Time Series Forecasting},
  author = {Yong Liu and Tengge Hu and Haoran Zhang and Haixu Wu and Shiyu Wang and Lintao Ma and Mingsheng Long},
  year = {2024},
  booktitle = {International Conference on Learning Representations},
  url = {https://proceedings.iclr.cc/paper_files/paper/2024/file/2ea18fdc667e0ef2ad82b2b4d65147ad-Paper-Conference.pdf}
}

@inproceedings{timemmd,
  title = {{Time-MMD}: Multi-Domain Multimodal Dataset for Time Series Analysis},
  author = {Haoxin Liu and Shangqing Xu and Zhiyuan Zhao and Lingkai Kong and Harshavardhan Kamarthi and Aditya B. Sasanur and Megha Sharma and Jiaming Cui and Qingsong Wen and Chao Zhang and B. Aditya Prakash},
  year = {2024},
  booktitle = {Advances in Neural Information Processing Systems},
  url = {https://proceedings.neurips.cc/paper_files/paper/2024/hash/8e7768122f3eeec6d77cd2b424b72413-Abstract-Datasets_and_Benchmarks_Track.html}
}

@inproceedings{vot,
  title = {Unlocking the Value of Text: Event-Driven Reasoning and Multi-Level Alignment for Time Series Forecasting},
  author = {Siyuan Wang and Peng Chen and Yihang Wang and Wanghui Qiu and Chenjuan Guo and Bin Yang and Yang Shu},
  year = {2026},
  booktitle = {International Conference on Learning Representations},
  url = {https://proceedings.iclr.cc/paper_files/paper/2026/hash/34a1fc7890141f1ada3d8bc6199cce07-Abstract-Conference.html}
}

@article{restts,
  title = {Does Text Actually Help? Uncovering and Resolving Text Collapse in Multimodal Time Series Forecasting},
  author = {Huu Hiep Nguyen and Minh Hoang Nguyen and Dung Nguyen and Hung Le},
  year = {2026},
  journal = {arXiv preprint arXiv:2606.19413},
  url = {https://arxiv.org/abs/2606.19413}
}

@inproceedings{tats,
  title = {Language in the Flow of Time: Time-Series-Paired Texts Weaved into a Unified Temporal Narrative},
  author = {Zihao Li and Xiao Lin and Zhining Liu and Jiaru Zou and Ziwei Wu and Lecheng Zheng and Dongqi Fu and Yada Zhu and Hendrik Hamann and Hanghang Tong and Jingrui He},
  year = {2026},
  booktitle = {International Conference on Learning Representations},
  url = {https://openreview.net/forum?id=VFNHX7oPWj}
}

@inproceedings{huangcompetition,
  title = {Modality Competition: What Makes Joint Training of Multi-modal Network Fail in Deep Learning? ({P}rovably)},
  author = {Yu Huang and Junyang Lin and Chang Zhou and Hongxia Yang and Longbo Huang},
  year = {2022},
  booktitle = {Proceedings of the International Conference on Machine Learning},
  pages = {9226--9259},
  url = {https://proceedings.mlr.press/v162/huang22e.html}
}

@inproceedings{pengbalanced,
  title = {Balanced Multimodal Learning via On-the-Fly Gradient Modulation},
  author = {Xiaokang Peng and Yake Wei and Andong Deng and Dong Wang and Di Hu},
  year = {2022},
  booktitle = {Proceedings of the IEEE/CVF Conference on Computer Vision and Pattern Recognition},
  pages = {8238--8247},
  url = {https://arxiv.org/abs/2203.15332}
}

@inproceedings{raft,
  title = {Retrieval Augmented Time Series Forecasting},
  author = {Sungwon Han and Seungeon Lee and Meeyoung Cha and Sercan O. Arik and Jinsung Yoon},
  year = {2025},
  booktitle = {Proceedings of the International Conference on Machine Learning},
  pages = {21774--21797},
  url = {https://proceedings.mlr.press/v267/han25d.html}
}

@inproceedings{softclt,
  title = {Soft Contrastive Learning for Time Series},
  author = {Seunghan Lee and Taeyoung Park and Kibok Lee},
  year = {2024},
  booktitle = {International Conference on Learning Representations},
  url = {https://openreview.net/forum?id=pAsQSWlDUf}
}

@inproceedings{ctrl,
  author = {Kim, Minkyoung and Ji, Daeun and Lee, Yohan and Kim, Beomsoo and Jang, Beakcheol},
  title = {{CTRL}: Control-Based Time Series Forecasting with {LLM}-Guided Residual Learning},
  booktitle = {Findings of the Association for Computational Linguistics: ACL 2026},
  year = {2026},
  pages = {21952--21968},
  publisher = {Association for Computational Linguistics},
  url = {https://aclanthology.org/2026.findings-acl.1104/}
}

@article{tess,
  author = {Li, Lehui and Wang, Yuyao and Yan, Jisheng and Zhang, Wei and Deng, Jinliang and Sun, Haoliang and Han, Zhongyi and Gong, Yongshun},
  title = {From Text to Forecasts: Bridging Modality Gap with Temporal Evolution Semantic Space},
  journal = {arXiv preprint arXiv:2603.12664},
  year = {2026},
  url = {https://arxiv.org/abs/2603.12664}
}

@inproceedings{prose,
  author = {Wu, Jintao and Xue, Xin and Cao, Yabin and Qi, Peng and Zhao, Su and Chen, Shuai and Lin, Wei and Chen, Tianyu and Zhou, Haoyi},
  title = {Predictive Language Grounding for Event-Driven Time Series Forecasting via Dual-Path Event Injection},
  booktitle = {Findings of the Association for Computational Linguistics: EMNLP 2026},
  year = {2026},
  pages = {37728--37745},
  publisher = {Association for Computational Linguistics},
  url = {https://aclanthology.org/2026.findings-emnlp.1764/}
}

@article{sridhar,
  author = {Sridhar, Karthik and Gupta, Atharva and Pradhan, Nishant and Mandal, Murari and Kumar, Dhruv and Deshpande, Saurabh},
  title = {Semantics or Structure? Auditing Text Sensitivity in Multimodal Time-Series Forecasting},
  journal = {arXiv preprint arXiv:2608.22321},
  year = {2026},
  url = {https://arxiv.org/abs/2608.22321}
}

@article{tgforecaster,
  title = {Beyond Trend and Periodicity: Guiding Time Series Forecasting with Textual Cues},
  author = {Zhijian Xu and Yuxuan Bian and Jianyuan Zhong and Xiangyu Wen and Qiang Xu},
  year = {2024},
  journal = {arXiv preprint arXiv:2405.13522v2},
  url = {https://arxiv.org/abs/2405.13522v2}
}

@inproceedings{newsforecast,
  title = {From News to Forecast: Integrating Event Analysis in {LLM}-Based Time Series Forecasting with Reflection},
  author = {Xinlei Wang and Maike Feng and Jing Qiu and Jinjin Gu and Junhua Zhao},
  year = {2024},
  booktitle = {Advances in Neural Information Processing Systems},
  url = {https://proceedings.neurips.cc/paper_files/paper/2024/file/6aef8bffb372096ee73d98da30119f89-Paper-Conference.pdf}
}

@inproceedings{timesx,
  title = {Rethinking Multimodal Time-Series Forecasting Evaluation},
  author = {Haoxin Liu and Yichen Zhou and Rajat Sen and B. Aditya Prakash and Abhimanyu Das},
  year = {2026},
  booktitle = {Proceedings of the 43rd International Conference on Machine Learning},
  series = {Proceedings of Machine Learning Research},
  volume = {306},
  pages = {80183--80283},
  publisher = {PMLR},
  url = {https://proceedings.mlr.press/v306/liu26go.html}
}

@article{xmatch,
  title = {{XMatch}: Enhancing Covariate-Aware Time Series Forecasting through Tree-Structured Exogenous Matching},
  author = {Ziyang Zhang and Hanyin Cheng and Xiangfei Qiu and Yang Shu and Bin Yang and Chenjuan Guo},
  year = {2026},
  journal = {arXiv preprint arXiv:2609.34939},
  url = {https://arxiv.org/abs/2609.34939}
}

@article{race,
  title = {{RACE}: Residual-Aware Test-Time Adaptation for Neighbor-Rich Time-Series Foundation Model Forecasting},
  author = {Hao-Nan Shi and Tong Wu and Chen-Cong Sun and Yuan Jiang and Han-Jia Ye and De-Chuan Zhan},
  year = {2026},
  journal = {arXiv preprint arXiv:2610.00405},
  url = {https://arxiv.org/abs/2610.00405}
}

@inproceedings{mpnet,
  title = {{MPNet}: Masked and Permuted Pre-training for Language Understanding},
  author = {Kaitao Song and Xu Tan and Tao Qin and Jianfeng Lu and Tie-Yan Liu},
  year = {2020},
  booktitle = {Advances in Neural Information Processing Systems},
  url = {https://proceedings.neurips.cc/paper_files/paper/2020/hash/c3a690be93aa602ee2dc0ccab5b7b67e-Abstract.html}
}

@inproceedings{gpt4mts,
  title = {{GPT4MTS}: Prompt-Based Large Language Model for Multimodal Time-Series Forecasting},
  author = {Furong Jia and Kevin Wang and Yixiang Zheng and Defu Cao and Yan Liu},
  year = {2024},
  booktitle = {Proceedings of the AAAI Conference on Artificial Intelligence},
  volume = {38},
  number = {21},
  pages = {23343--23351},
  doi = {10.1609/aaai.v38i21.30383},
  url = {https://ojs.aaai.org/index.php/AAAI/article/view/30383}
}

@inproceedings{timevlm,
  title = {{Time-VLM}: Exploring Multimodal Vision-Language Models for Augmented Time Series Forecasting},
  author = {Siru Zhong and Weilin Ruan and Ming Jin and Huan Li and Qingsong Wen and Yuxuan Liang},
  year = {2025},
  booktitle = {Proceedings of the 42nd International Conference on Machine Learning},
  series = {Proceedings of Machine Learning Research},
  volume = {267},
  pages = {78478--78497},
  publisher = {PMLR},
  url = {https://proceedings.mlr.press/v267/zhong25a.html}
}

@inproceedings{calf,
  title = {{CALF}: Aligning {LLM}s for Time Series Forecasting via Cross-Modal Fine-Tuning},
  author = {Peiyuan Liu and Hang Guo and Tao Dai and Naiqi Li and Jigang Bao and Xudong Ren and Yong Jiang and Shu-Tao Xia},
  year = {2025},
  booktitle = {Proceedings of the AAAI Conference on Artificial Intelligence},
  volume = {39},
  number = {18},
  pages = {18915--18923},
  doi = {10.1609/aaai.v39i18.34082},
  url = {https://ojs.aaai.org/index.php/AAAI/article/view/34082}
}

@inproceedings{jia2024gpt4mts,
  title     = {{GPT4MTS}: Prompt-based Large Language Model for Multimodal Time-series Forecasting},
  author    = {Furong Jia and Kevin Wang and Yixiang Zheng and Defu Cao and Yan Liu},
  booktitle = {Proceedings of the AAAI Conference on Artificial Intelligence},
  volume    = {38},
  number    = {21},
  pages     = {23343--23351},
  year      = {2024},
  doi       = {10.1609/aaai.v38i21.30383}
}

@article{he2026ratl,
  author = {He, Yuchen and Cang, Yueyang and Ning, Zhiyuan and Wang, Ningyu and Shi, Li},
  title = {{RATL}: Learning from Retrieved Residuals for Robust Multivariate Time-Series Forecasting},
  journal = {arXiv preprint arXiv:2609.03937},
  year = {2026},
  url = {https://arxiv.org/abs/2609.03937}
}

@inproceedings{williams2025contextiskey,
  author = {Williams, Andrew Robert and Ashok, Arjun and Marcotte, {\'E}tienne and Zantedeschi, Valentina and Subramanian, Jithendaraa and Riachi, Roland and Requeima, James and Lacoste, Alexandre and Rish, Irina and Chapados, Nicolas and Drouin, Alexandre},
  title = {Context is Key: A Benchmark for Forecasting with Essential Textual Information},
  booktitle = {Proceedings of the 42nd International Conference on Machine Learning},
  year = {2025},
  series = {Proceedings of Machine Learning Research},
  volume = {267},
  pages = {66887--66944},
  publisher = {PMLR},
  url = {https://proceedings.mlr.press/v267/williams25a.html}
}

@article{andrews2026whendoestextinform,
  author = {Andrews, Emma and Mengaldo, Gianmarco},
  title = {When Does Text Inform? {Benchmarking} Information-Theoretic Metrics for Multimodal Time-Series Forecasting},
  journal = {arXiv preprint arXiv:2609.11282},
  year = {2026},
  url = {https://arxiv.org/abs/2609.11282}
}

@article{bai2024newsload,
  author = {Bai, Yun and Camal, Simon and Michiorri, Andrea},
  title = {News and Load: A Quantitative Exploration of Natural Language Processing Applications for Forecasting Day-Ahead Electricity System Demand},
  journal = {IEEE Transactions on Power Systems},
  year = {2024},
  volume = {39},
  number = {5},
  pages = {6222--6234},
  doi = {10.1109/TPWRS.2024.3361074},
  url = {https://doi.org/10.1109/TPWRS.2024.3361074}
}

@inproceedings{xu2018stockmovement,
  author = {Xu, Yumo and Cohen, Shay B.},
  title = {Stock Movement Prediction from Tweets and Historical Prices},
  booktitle = {Proceedings of the 56th Annual Meeting of the Association for Computational Linguistics (Volume 1: Long Papers)},
  year = {2018},
  pages = {1970--1979},
  publisher = {Association for Computational Linguistics},
  doi = {10.18653/v1/P18-1183},
  url = {https://aclanthology.org/P18-1183/}
}

@inproceedings{kim2017hadamard,
  author = {Kim, Jin-Hwa and On, Kyoung-Woon and Lim, Woosang and Kim, Jeonghee and Ha, Jung-Woo and Zhang, Byoung-Tak},
  title = {{Hadamard} Product for Low-rank Bilinear Pooling},
  booktitle = {International Conference on Learning Representations},
  year = {2017},
  url = {https://openreview.net/forum?id=r1rhWnZkg}
}

@inproceedings{wang2025chattime,
  author = {Wang, Chengsen and Qi, Qi and Wang, Jingyu and Sun, Haifeng and Zhuang, Zirui and Wu, Jinming and Zhang, Lei and Liao, Jianxin},
  title = {{ChatTime}: A Unified Multimodal Time Series Foundation Model Bridging Numerical and Textual Data},
  booktitle = {Proceedings of the AAAI Conference on Artificial Intelligence},
  volume = {39},
  number = {12},
  pages = {12694--12702},
  year = {2025},
  doi = {10.1609/aaai.v39i12.33384}
}

@article{mou2025mmitransformer,
  author = {Mou, Shangyang and Xue, Qiang and Chen, Jinhui and Takiguchi, Tetsuya and Ariki, Yasuo},
  title = {{MM-iTransformer}: A Multimodal Approach to Economic Time Series Forecasting with Textual Data},
  journal = {Applied Sciences},
  volume = {15},
  number = {3},
  pages = {1241},
  year = {2025},
  doi = {10.3390/app15031241}
}

@article{zhang2026multimodality,
  author = {Zhang, Xiyuan and Han, Boran and Fang, Haoyang and Ansari, Abdul Fatir and Zhang, Shuai and Robinson, Danielle Maddix and Hu, Cuixiong and Wilson, Andrew Gordon and Mahoney, Michael and Wang, Hao and Liu, Yan and Bohlke-Schneider, Michael and Rangwala, Huzefa and Karypis, George and Wang, Yuyang},
  title = {When Does Multimodality Lead to Better Time Series Forecasting?},
  journal = {Transactions on Machine Learning Research},
  year = {2026},
  url = {https://www.amazon.science/publications/when-does-multimodality-lead-to-better-time-series-forecasting}
}

@inproceedings{chang2025timeimm,
  author = {Chang, Ching and Hwang, Jeehyun and Shi, Yidan and Wang, Haixin and Peng, Wen-Chih and Chen, Tien-Fu and Wang, Wei},
  title = {{TIME-IMM}: A Dataset and Benchmark for Irregular Multimodal Multivariate Time Series},
  booktitle = {Advances in Neural Information Processing Systems},
  volume = {38},
  year = {2025},
  doi = {10.52202/085713-1533}
}

@article{liu2025dpgpt4mts,
  author = {Liu, Chanjuan and Wang, Shengzhi and Zhu, Enqiang},
  title = {{DP-GPT4MTS}: Dual-Prompt Large Language Model for Textual-Numerical Time Series Forecasting},
  journal = {arXiv preprint arXiv:2508.04239},
  year = {2025},
  doi = {10.48550/arXiv.2508.04239},
  url = {https://arxiv.org/abs/2508.04239}
}

@inproceedings{ni2024mole,
  author = {Ni, Ronghao and Lin, Zinan and Wang, Shuaiqi and Fanti, Giulia},
  title = {Mixture-of-Linear-Experts for Long-term Time Series Forecasting},
  booktitle = {Proceedings of the 27th International Conference on Artificial Intelligence and Statistics},
  series = {Proceedings of Machine Learning Research},
  volume = {238},
  pages = {4672--4680},
  year = {2024},
  publisher = {PMLR},
  url = {https://proceedings.mlr.press/v238/ni24a.html}
}

@inproceedings{qiu2026channelsurvey,
  author = {Qiu, Xiangfei and Cheng, Hanyin and Wu, Xingjian and Lu, Junkai and Hu, Jilin and Guo, Chenjuan and Jensen, Christian S. and Yang, Bin},
  title = {A Comprehensive Survey of Deep Learning for Multivariate Time Series Forecasting: A Channel Strategy Perspective},
  booktitle = {Proceedings of the Thirty-Fifth International Joint Conference on Artificial Intelligence},
  pages = {7995--8003},
  year = {2026},
  doi = {10.24963/ijcai.2026/887},
  url = {https://ijcai.org/proceedings/2026/887}
}

@inproceedings{ge2026eventtsf,
  author = {Ge, Yunfeng and Jin, Ming and Zhao, Yiji and Li, Hongyan and Du, Bo and Xu, Chang and Pan, Shirui},
  title = {{EVENTTSF}: Event-Aware Non-Stationary Time Series Forecasting},
  booktitle = {Proceedings of the Thirty-Fifth International Joint Conference on Artificial Intelligence},
  pages = {4313--4321},
  year = {2026},
  doi = {10.24963/ijcai.2026/480},
  url = {https://ijcai.org/proceedings/2026/480}
}

@inproceedings{koval2025multimodal,
  author = {Koval, Ross and Andrews, Nicholas and Yan, Xifeng},
  title = {Multimodal Language Models for Financial Forecasting from Interleaved Sequences of Text and Time Series},
  booktitle = {Proceedings of the 14th International Joint Conference on Natural Language Processing and the 4th Conference of the Asia-Pacific Chapter of the Association for Computational Linguistics},
  pages = {987--1001},
  year = {2025},
  publisher = {The Asian Federation of Natural Language Processing and The Association for Computational Linguistics},
  doi = {10.18653/v1/2025.ijcnlp-long.54},
  url = {https://aclanthology.org/2025.ijcnlp-long.54/}
}

@article{zhou2026contextrouting,
  author = {Zhou, Ruizhe and Du, Gaoyuan and Liu, Xiaoyang and Yao, Haoqi and Chakrabarti, Deepayan and Lin, Jiating and Shen, Yixuan},
  title = {When Does Context Routing Help? A Systematic Study of Multi-Modal Fusion in Time Series Forecasting},
  journal = {arXiv preprint arXiv:2608.25128},
  year = {2026},
  url = {https://arxiv.org/abs/2608.25128}
}

@inproceedings{lau2026decoupling,
  author = {Lau, Tsz-Yeung and Markov, Konstantin},
  title = {Decoupling Trends and Shocks: A Two-Stage Framework for Robust Multimodal Time Series Forecasting},
  booktitle = {2026 20th IIAI International Congress on Advanced Applied Informatics (IIAI-AAI)},
  pages = {570--575},
  year = {2026},
  publisher = {IEEE},
  doi = {10.23919/IIAI-AAICPS00095.2026.00106},
  url = {https://web-ext.u-aizu.ac.jp/~markov/pubs/IIAI-AAI_26.pdf}
}

@inproceedings{dlinear,
  author    = {Ailing Zeng and Muxi Chen and Lei Zhang and Qiang Xu},
  title     = {Are {Transformers} Effective for Time Series Forecasting?},
  booktitle = {Proceedings of the AAAI Conference on Artificial Intelligence},
  year      = {2023},
  volume    = {37},
  pages     = {11121--11128},
  doi       = {10.1609/aaai.v37i9.26317},
  url       = {https://ojs.aaai.org/index.php/AAAI/article/view/26317}
}

@inproceedings{transformer,
  author    = {Ashish Vaswani and Noam Shazeer and Niki Parmar and
               Jakob Uszkoreit and Llion Jones and Aidan N. Gomez and
               {\L}ukasz Kaiser and Illia Polosukhin},
  title     = {Attention Is All You Need},
  booktitle = {Advances in Neural Information Processing Systems},
  year      = {2017},
  volume    = {30},
  pages     = {5998--6008},
  url       = {https://proceedings.neurips.cc/paper_files/paper/2017/hash/3f5ee243547dee91fbd053c1c4a845aa-Abstract.html}
}

@inproceedings{film,
  author    = {Tian Zhou and Ziqing Ma and Xue Wang and Qingsong Wen and
               Liang Sun and Tao Yao and Wotao Yin and Rong Jin},
  title     = {{FiLM}: Frequency Improved {Legendre} Memory Model for
               Long-Term Time Series Forecasting},
  booktitle = {Advances in Neural Information Processing Systems},
  year      = {2022},
  volume    = {35},
  pages     = {12677--12690},
  doi       = {10.52202/068431-0921},
  url       = {https://proceedings.neurips.cc/paper_files/paper/2022/hash/524ef58c2bd075775861234266e5e020-Abstract-Conference.html}
}

@inproceedings{autoformer,
  author    = {Haixu Wu and Jiehui Xu and Jianmin Wang and Mingsheng Long},
  title     = {{Autoformer}: Decomposition Transformers with Auto-Correlation
               for Long-Term Series Forecasting},
  booktitle = {Advances in Neural Information Processing Systems},
  year      = {2021},
  volume    = {34},
  pages     = {22419--22430},
  url       = {https://proceedings.neurips.cc/paper_files/paper/2021/hash/bcc0d400288793e8bdcd7c19a8ac0c2b-Abstract.html}
}

@inproceedings{informer,
  author    = {Haoyi Zhou and Shanghang Zhang and Jieqi Peng and
               Shuai Zhang and Jianxin Li and Hui Xiong and Wancai Zhang},
  title     = {{Informer}: Beyond Efficient {Transformer} for Long
               Sequence Time-Series Forecasting},
  booktitle = {Proceedings of the AAAI Conference on Artificial Intelligence},
  year      = {2021},
  volume    = {35},
  pages     = {11106--11115},
  doi       = {10.1609/aaai.v35i12.17325},
  url       = {https://ojs.aaai.org/index.php/AAAI/article/view/17325}
}

\appendix

\label{sec:appendix}
\appendix
\renewcommand{\thetable}{\arabic{table}}

\renewcommand{\thefigure}{\arabic{figure}}
\counterwithin{equation}{section}
\counterwithin{algorithm}{section}

\section{Dataset and Evaluation Details}
\label{app:data-evaluation}

\subsection{Datasets and Forecasting Configurations}
\label{app:forecast-configurations}

We evaluate ReMaTS on nine Time-MMD domains \citep{timemmd}, following the data version, preprocessing protocol, and forecasting configurations used by VoT \citep{vot}. All data are split chronologically into training, validation, and test sets at a ratio of 70\%, 10\%, and 20\%, respectively. Table~\ref{tab:appendix-forecast-configurations} lists the lookback and prediction lengths used for each domain.

\begin{table}[H]
\centering
\caption{Forecasting configurations for the nine Time-MMD domains.}
\label{tab:appendix-forecast-configurations}

\begingroup
\setlength{\tabcolsep}{4pt}
\renewcommand{\arraystretch}{1.35}
\small

\begin{tabular*}{\columnwidth}{@{\extracolsep{\fill}}lcc@{}}
\toprule
\multirow{2}{*}{\textbf{Domain}}
& \multirow{2}{*}{\textbf{Lookback $L$}}
& \textbf{Prediction} \\

& & \textbf{horizons $H$} \\

\midrule

Agriculture & 8  & $\{6,8,10,12\}$ \\
Climate     & 8  & $\{6,8,10,12\}$ \\
Economy     & 8  & $\{6,8,10,12\}$ \\
Energy      & 36 & $\{12,24,36,48\}$ \\
Environment & 96 & $\{48,96,192,336\}$ \\
Health      & 36 & $\{12,24,36,48\}$ \\
Security    & 8  & $\{6,8,10,12\}$ \\
SocialGood  & 8  & $\{6,8,10,12\}$ \\
Traffic     & 8  & $\{6,8,10,12\}$ \\

\bottomrule
\end{tabular*}

\endgroup
\end{table}

Numerical data are standardized using training-set statistics, which are also applied to the validation and test sets. Text comes from two sources, Report and Search, and only information available before the forecast origin is used. Historical matching pairs are constructed only from training samples, without using validation or test data.

\subsection{Evaluation Metrics}
\label{app:evaluation-metrics}

We use mean squared error (MSE) and mean absolute error (MAE) to measure forecasting performance. For a task with $N$ test samples and prediction length $H$, the two metrics are defined as
\begin{align}
\mathrm{MSE}
&=\frac{1}{NH}\sum_{i=1}^{N}\sum_{h=1}^{H}
(\widehat y_{i,h}-y_{i,h})^2,
\label{eq:appendix-mse}\\
\mathrm{MAE}
&=\frac{1}{NH}\sum_{i=1}^{N}\sum_{h=1}^{H}
\lvert\widehat y_{i,h}-y_{i,h}\rvert,
\label{eq:appendix-mae}
\end{align}
where $\widehat y_{i,h}$ and $y_{i,h}$ are the predicted and true values at forecast step $h$ for sample $i$, respectively.

Following the VoT evaluation protocol, the final result for each domain is the arithmetic mean of the errors over four prediction horizons. For MSE, the domain-level average is calculated as follows:
\begin{equation}
\overline{\mathrm{MSE}}_d
=\frac{1}{4}\sum_{H\in\mathcal H_d}\mathrm{MSE}_{d,H},
\label{eq:appendix-horizon-average}
\end{equation}
where $\mathcal H_d$ is the set of prediction horizons for domain $d$. MAE is aggregated in the same way.

Because the numerical scales differ substantially across domains, we report forecasting errors separately for each domain. In the cross-domain sensitivity analysis, we additionally compare relative MSE to avoid the influence of different raw error scales when comparing results across domains.

\begin{table*}[!b]
\centering
\caption{Comparison between our local iTransformer reproduction and
the results reported by VoT.}
\label{tab:appendix-backbone-reproduction}

\begingroup
\small
\setlength{\tabcolsep}{5pt}
\renewcommand{\arraystretch}{1.35}

\begin{tabularx}{\textwidth}
{l*{5}{>{\centering\arraybackslash}X}}

\toprule

\multirow{2}{*}{\textbf{Domain}}
& \multicolumn{2}{c}{\textbf{VoT iTransformer}}
& \multicolumn{2}{c}{\textbf{Local iTransformer}}
& \textbf{Relative MSE} \\

\cmidrule(lr){2-3}
\cmidrule(lr){4-5}

& \textbf{MSE} & \textbf{MAE}
& \textbf{MSE} & \textbf{MAE}
& \textbf{difference} \\

\midrule

\rowcolor{highlightrow}
Agriculture & 0.220 & 0.308 & 0.221 & 0.301 & $+0.45\%$ \\

Climate & 1.135 & 0.865 & 1.130 & 0.859 & $-0.44\%$ \\

\rowcolor{highlightrow}
Economy & 0.222 & 0.378 & 0.222 & 0.379 & $0.00\%$ \\

Energy & 0.269 & 0.382 & 0.255 & 0.369 & $-5.20\%$ \\

\rowcolor{highlightrow}
Environment & 0.276 & 0.386 & 0.279 & 0.388 & $+1.09\%$ \\

Health & 1.519 & 0.833 & 1.510 & 0.780 & $-0.59\%$ \\

\rowcolor{highlightrow}
Security & 75.042 & 4.217 & 76.000 & 4.290 & $+1.28\%$ \\

SocialGood & 0.961 & 0.463 & 0.952 & 0.475 & $-0.94\%$ \\

\rowcolor{highlightrow}
Traffic & 0.184 & 0.238 & 0.183 & 0.237 & $-0.54\%$ \\

\bottomrule
\end{tabularx}

\endgroup
\end{table*}

\subsection{Reproducibility of the Numerical Backbone}
To verify that our local experiments are comparable with the evaluation protocol used by VoT, we retrain the numerical-only iTransformer under the same forecasting configurations and compare its results with the corresponding baseline reported by VoT across all nine Time-MMD domains.

Table~\ref{tab:appendix-backbone-reproduction} presents the average MSE and MAE in nine domains, together with the MSE difference between our local reproduction and the VoT-reported result. We define the relative difference as
\begin{equation}
\Delta_d
=\frac{\mathrm{MSE}_{\mathrm{Local},d}-\mathrm{MSE}_{\mathrm{VoT},d}}
{\mathrm{MSE}_{\mathrm{VoT},d}}\times100\%.
\label{eq:appendix-backbone-difference}
\end{equation}

The locally trained iTransformer is generally close to the numerical-only baseline reported by VoT. The relative MSE difference is within 1.5\% in eight of the nine domains, with particularly small differences in Economy and Agriculture. Energy shows the largest relative difference, with the local MSE approximately 5.2\% lower than the value reported by VoT. The MAE values of the two experiments are also generally close.

These results show that our local iTransformer training reproduces the numerical-only forecasting performance reported by VoT reasonably well in most domains. Because the numerical backbone underlies the conditional residual learning in ReMaTS, this consistency also provides a reliable starting point for subsequent experiments. Under the same data splits and forecasting configurations, our main comparison uses the other baseline scores publicly reported by VoT to evaluate ReMaTS against existing methods.

\section{Implementation Details}
\label{app:implementation}

\subsection{Text Processing and Model Configurations}
\label{app:text-model-configurations}

ReMaTS uses iTransformer as its numerical forecasting backbone and a frozen MPNet encoder for Report and Search text.

For each forecast window, we aggregate the text representations from the two sources separately to obtain 768-dimensional window-level semantic vectors. After normalization, the text representations are centered by subtracting the training-set mean for the corresponding source. The text encoder remains frozen during model training.

Report and Search have separate CCRD residual experts. In each expert, bias-free linear projections map the numerical state and centered text representation into a shared space, and their elementwise product models the conditional interaction between the two modalities. The output mapping is initialized to zero so that the text expert begins learning from zero correction.

The dynamic router generates fusion weights from the numerical state, the number of texts from each source, and source-availability indicators. For a missing text source, its fusion weight is masked and the remaining weights are renormalized. When neither source is available, the model directly returns the numerical backbone forecast.

To clarify the implementation at inference, Algorithm~\ref{alg:appendix-inference} gives the complete process from numerical inputs to the final prediction. In contrast to training, inference uses only the current historical window and its available text, without historical matching or nearest-neighbor retrieval.

\begin{algorithm}[!htbp]
\caption{Source-adaptive forecasting with ReMaTS}
\label{alg:appendix-inference}
\begin{algorithmic}[1]
\setlength{\itemsep}{1.5pt}
\Require Historical series $X_i$, time features $D_i$, Report text $\mathcal T_i^R$, Search text $\mathcal T_i^S$
\Ensure Final forecast $\widehat Y_i$
\State $(N_i,z_i)\gets\operatorname{FrozenBackbone}(X_i,D_i)$
\For{$s\in\{R,S\}$}
    \State $m_i^{(s)}\gets\mathbf{1}[\mathcal T_i^{(s)}\text{ is available}]$
    \State $c_i^{(s)}\gets\operatorname{NumberOfTexts}(\mathcal T_i^{(s)})$
    \If{$m_i^{(s)}=1$}
        \State $e_i^{(s)}\gets\operatorname{EncodeAndAggregate}(\mathcal T_i^{(s)})$
        \State $\widetilde e_i^{(s)}\gets e_i^{(s)}-\bar e_{\mathrm{train}}^{(s)}$
        \State $g_i^{(s)}\gets\operatorname{CCRD}_s(z_i,\widetilde e_i^{(s)})$
    \Else
        \State $g_i^{(s)}\gets0$
    \EndIf
\EndFor
\State $\boldsymbol\alpha_i\gets\operatorname{Router}(z_i,c_i^R,c_i^S,m_i^R,m_i^S)$
\State $\boldsymbol\alpha_i\gets\operatorname{MaskAndNormalize}(\boldsymbol\alpha_i,m_i^R,m_i^S)$
\State $\widehat Y_i\gets N_i+\alpha_i^R g_i^R+\alpha_i^S g_i^S$
\State \Return $\widehat Y_i$
\end{algorithmic}
\end{algorithm}

Algorithm~\ref{alg:appendix-inference} shows the modular implementation of numerical forecasting and text-based correction. The frozen numerical backbone provides the base forecast. The two text experts generate source-specific residual corrections using the current numerical state, and the dynamic router assigns fusion weights to the available branches.

Because historical matching is used only to construct additional supervision during training, inference requires neither a matched-sample repository nor historical nearest-neighbor retrieval. The final forecast depends only on the current inputs and trained network parameters.

\subsection{Training Configurations}
\label{app:training-configurations}

We use the Adam optimizer with a learning rate of $1 \times 10^{-4}$ and a batch size of 32. Training is conducted for a maximum of 50 epochs, with early stopping patience set to 20 epochs.

For numerical-history matching, we select at most
$K=5$ eligible nearest neighbors for each training window,
deduplicate the resulting candidate pairs, and retain
the closest $25\%$ according to historical distance.
The coefficient of the matched-difference loss is set to $0.5$.

ReMaTS uses staged optimization to train the numerical backbone, text residual experts, and dynamic router in sequence. The objectives for the three stages are numerical forecasting MSE, the joint residual loss, and final forecasting MSE, respectively. The training procedure is described in the main Method section.

All experiments were conducted on a shared computing server equipped with eight NVIDIA GeForce RTX 4090 D GPUs, each with 24 GB of memory, and an Intel Xeon Platinum 8358 CPU. The operating system was Ubuntu 24.04.4 LTS.

\section{Additional Experimental Results}
\label{app:additional-results}

\subsection{Detailed Results Across Forecasting Horizons}
\label{app:horizon-results}

The main text reports ReMaTS results averaged over four prediction horizons in nine Time-MMD domains. To provide the complete experimental record, Table~\ref{tab:appendix-horizon-results} shows test MSE and MAE at each prediction horizon in each domain. All results are from the complete ReMaTS model.

\begin{table*}[t]
\centering
\caption{ReMaTS forecasting results at four prediction horizons across nine Time-MMD domains. The average is the arithmetic mean over the four horizons. Horizon values are listed in Table~\ref{tab:appendix-forecast-configurations}.}
\label{tab:appendix-horizon-results}

\begingroup
\small
\renewcommand{\arraystretch}{1.35}
\setlength{\tabcolsep}{5pt}

\begin{tabularx}{\textwidth}
{ll*{5}{>{\centering\arraybackslash}X}}

\toprule
\textbf{Domain} & \textbf{Metric}
& \textbf{$H_1$} & \textbf{$H_2$}
& \textbf{$H_3$} & \textbf{$H_4$}
& \textbf{Average} \\
\midrule

\rowcolor{highlightrow}
Agriculture & MSE & 0.118 & 0.161 & 0.202 & 0.256 & \textbf{0.184} \\
\rowcolor{highlightrow}
            & MAE & 0.249 & 0.275 & 0.300 & 0.334 & \textbf{0.289} \\

Climate     & MSE & 1.006 & 1.014 & 1.033 & 1.033 & \textbf{1.022} \\
            & MAE & 0.808 & 0.811 & 0.815 & 0.818 & \textbf{0.813} \\

\rowcolor{highlightrow}
Economy     & MSE & 0.147 & 0.180 & 0.196 & 0.207 & \textbf{0.183} \\
\rowcolor{highlightrow}
            & MAE & 0.300 & 0.328 & 0.348 & 0.354 & \textbf{0.333} \\

Energy      & MSE & 0.094 & 0.186 & 0.249 & 0.334 & \textbf{0.216} \\
            & MAE & 0.225 & 0.322 & 0.378 & 0.421 & \textbf{0.336} \\

\rowcolor{highlightrow}
Environment & MSE & 0.268 & 0.266 & 0.253 & 0.243 & \textbf{0.257} \\
\rowcolor{highlightrow}
            & MAE & 0.377 & 0.370 & 0.364 & 0.359 & \textbf{0.367} \\

Health      & MSE & 0.876 & 1.144 & 1.282 & 1.397 & \textbf{1.175} \\
            & MAE & 0.623 & 0.746 & 0.789 & 0.840 & \textbf{0.749} \\

\rowcolor{highlightrow}
Security    & MSE & 61.573 & 65.803 & 69.617 & 73.583 & \textbf{67.644} \\
\rowcolor{highlightrow}
            & MAE & 3.637 & 3.768 & 3.864 & 3.914 & \textbf{3.796} \\

SocialGood  & MSE & 0.756 & 0.852 & 0.968 & 1.063 & \textbf{0.910} \\
            & MAE & 0.364 & 0.409 & 0.452 & 0.509 & \textbf{0.434} \\

\rowcolor{highlightrow}
Traffic     & MSE & 0.145 & 0.153 & 0.161 & 0.168 & \textbf{0.157} \\
\rowcolor{highlightrow}
            & MAE & 0.209 & 0.212 & 0.220 & 0.221 & \textbf{0.215} \\

\bottomrule
\end{tabularx}

\endgroup
\end{table*}

For Agriculture, Climate, Economy, Security, SocialGood, and Traffic, $H_1$--$H_4$ correspond to 6, 8, 10, and 12. For Energy and Health, they correspond to 12, 24, 36, and 48. For Environment, they correspond to 48, 96, 192, and 336. The last column is the arithmetic mean over the four prediction horizons for each domain.

The results for individual horizons show that error patterns differ across domains. Agriculture, Economy, Energy, Health, Security, SocialGood, and Traffic generally show higher forecasting errors at longer horizons, with more pronounced increases in some domains than in others.

Climate shows only relatively limited changes in MSE as the prediction horizon increases. Environment follows a different pattern. Its MSE decreases gradually from 0.268 at $H=48$ to 0.243 at $H=336$, and MAE changes in the same direction.

These observations show that the relationship between prediction horizon and forecasting error is not identical across domains. In addition to the prediction horizon, the characteristics of the data and the composition of samples in different forecasting tasks may affect the final error. The complete horizon-specific results therefore complement the domain averages and clarify the model's performance under different forecasting conditions.

\subsection{Effect of Source-Adaptive Routing}
\label{app:routing}

To investigate the effects of source-aware modeling and
dynamic fusion on forecasting performance, we compare
three model configurations: No Router, Static Router,
and Dynamic Router. All three configurations use the same frozen numerical backbone and MPNet text encoder, but differ in their text residual modeling and prediction fusion strategies for handling report and search text.

\textbf{No Router} merges Report and Search texts into
a unified text input without distinguishing their sources.
Specifically, the MPNet representations of all available
texts within the same historical window are equally
averaged and L2-normalized to obtain a mixed text
representation. A single CCRD residual expert is then
trained using the centered text representation and the
numerical hidden state, while retaining the Match25
matching strategy and residual-difference supervision.

\textbf{Static Router} retains two separate residual
experts for Report and Search and combines their
predictions using globally fixed weights. After the
residual experts are trained and frozen, two nonnegative
fusion coefficients are obtained by minimizing the
validation MSE, subject to the constraint that their
sum does not exceed one. The weights are optimized
separately for each domain, prediction horizon, and
random seed, and remain fixed across all samples and
forecasting steps of the corresponding model.

\textbf{Dynamic Router} represents the complete ReMaTS
model, which also retains two source-specific residual
experts but achieves sample-adaptive fusion through a
dynamic router. Based on the current numerical hidden
state, the number of texts from each source, and source
availability, the router generates fusion weights to
dynamically adjust the relative contributions of the
numerical forecast and source-specific residual
corrections. The router is optimized on the training
set, with model selection based on validation
performance.

Table~\ref{tab:appendix-routing} summarizes the average
forecasting results of the three configurations
across nine Time-MMD domains.

\begin{table*}[t]
\centering
\caption{Comparison of routing strategies across nine 
Time-MMD domains. The best result for each domain 
and metric is highlighted in \textcolor{red}{red}.}
\label{tab:full_routing}
\label{tab:appendix-routing}

\begingroup
\small
\setlength{\tabcolsep}{5pt}
\renewcommand{\arraystretch}{1.35}

\begin{tabularx}{\textwidth}
{@{}l*{6}{>{\centering\arraybackslash}X}@{}}

\toprule

\multirow{2}{*}{\textbf{Domain}}
& \multicolumn{2}{c}{\textbf{No Router}}
& \multicolumn{2}{c}{\textbf{Static Router}}
& \multicolumn{2}{c}{\textbf{Dynamic Router}} \\

\cmidrule(lr){2-3}
\cmidrule(lr){4-5}
\cmidrule(lr){6-7}

& \textbf{MSE} & \textbf{MAE}
& \textbf{MSE} & \textbf{MAE}
& \textbf{MSE} & \textbf{MAE} \\

\midrule

Agriculture
& 0.192 & 0.294
& 0.185 & 0.290
& \best{0.184} & \best{0.289} \\

Climate
& 1.040 & 0.816
& 1.060 & 0.825
& \best{1.022} & \best{0.813} \\

Economy
& 0.195 & 0.345
& 0.191 & 0.341
& \best{0.183} & \best{0.333} \\

Energy
& 0.225 & 0.347
& 0.225 & 0.345
& \best{0.216} & \best{0.336} \\

Environment
& 0.262 & 0.370
& 0.260 & 0.369
& \best{0.257} & \best{0.367} \\

Health
& 1.210 & 0.770
& 1.210 & 0.770
& \best{1.175} & \best{0.749} \\

Security
& 70.800 & 4.010
& 70.800 & 4.010
& \best{67.644} & \best{3.796} \\

SocialGood
& 0.925 & 0.426
& 0.925 & \best{0.425}
& \best{0.910} & 0.434 \\

Traffic
& 0.162 & 0.218
& 0.161 & 0.219
& \best{0.157} & \best{0.215} \\

\bottomrule
\end{tabularx}

\endgroup
\end{table*}

As shown in Table~\ref{tab:appendix-routing}, Dynamic Router achieves
the lowest MSE in all nine domains and the lowest MAE
in eight domains, demonstrating consistent forecasting
advantages. Compared with No Router, Dynamic Router
achieves notable improvements in domains such as
Economy, Health, and Security. Compared with Static
Router, Dynamic Router reduces MSE from 0.191 to
0.183 in Economy, from 1.060 to 1.022 in Climate,
and from 0.925 to 0.910 in SocialGood. These results
indicate that source-aware modeling and adaptive
fusion can effectively improve model performance
across different forecasting scenarios.

To further eliminate the influence of differences
in raw error scales across domains, we calculate
the cross-domain geometric mean MSE improvement
of Dynamic Router over the other fusion strategies:

\begingroup
\small
\begin{equation}
\operatorname{Gain}(v) =
\left(
1 -
\left[
\prod_{d=1}^{9}
\frac{\mathrm{MSE}_{\mathrm{Full},d}}
{\mathrm{MSE}_{v,d}}
\right]^{1/9}
\right)\times 100\%,
\label{eq:routing_gain}
\end{equation}
\endgroup

where $v$ denotes No Router or Static Router.
Dynamic Router achieves cross-domain geometric
mean MSE reductions of approximately 3.42\%
and 2.85\% relative to these two configurations,
respectively. This result further demonstrates
the overall effectiveness of source-aware fusion
across different domains and forecasting tasks.

This sample-adaptive mechanism is particularly
important for multi-source text. Report and Search
may provide different predictive information,
and their contributions may vary with the current
numerical state and text availability. Fixed fusion
weights apply the same combination proportions
to all samples, whereas dynamic routing adjusts
the contributions of source-specific residual
corrections based on the current inputs, allowing
the model to exploit complementary information
from multiple text sources more flexibly.

Overall, these results demonstrate the effectiveness
of source-specific residual modeling and adaptive
fusion in improving forecasting performance across
different domains.

\begin{figure*}[t]
\centering
\includegraphics[width=1.02\textwidth]{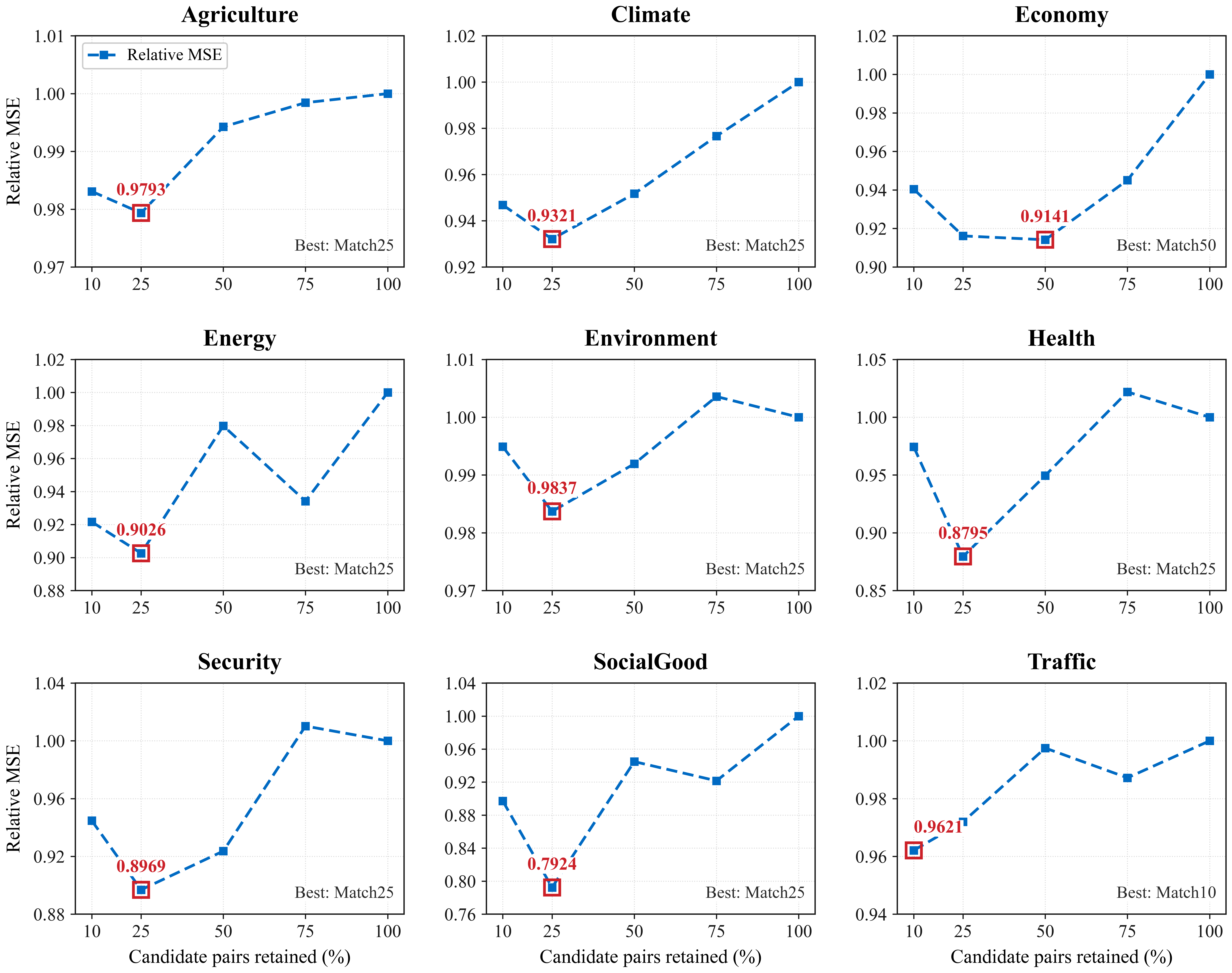}
\caption{Sensitivity to candidate-pair retention ratios across nine Time-MMD domains. MSE is normalized by Match100, with red boxes marking the best ratio in each domain. Lower is better.}
\label{fig:appendix-per-domain-matching}
\end{figure*}

\subsection{Per-Domain Sensitivity to the Matching Ratio}
\label{app:per-domain-matching}

To further analyze the effects of the matching ratio across
different domains, Figure~\ref{fig:appendix-per-domain-matching}
presents the relative MSE under different candidate-pair
retention ratios across nine Time-MMD domains, using
Match100 as the normalization baseline.

The results show that Match25 achieves the lowest MSE
in seven of the nine domains, namely Agriculture, Climate,
Energy, Environment, Health, Security, and SocialGood,
and ranks second in the remaining two domains, Economy
and Traffic. This indicates that Match25 achieves a
favorable balance between historical similarity and
difference-supervision coverage. It retains training
pairs with highly comparable numerical histories while
providing sufficient supervisory relationships, thereby
demonstrating good applicability across different domains and forecasting settings. And the optimal retention ratio is not identical across all domains. Economy achieves its lowest MSE at Match50, whereas Traffic favors the more selective Match10, indicating that the preferred degree of pair filtering varies across datasets.

The magnitude of performance improvement varies
considerably across domains. SocialGood achieves a
minimum relative MSE of 0.7924, representing a 20.76\%
reduction compared with Match100. Health, Security,
and Energy also show reductions of 12.05\%, 10.31\%,
and 9.74\%, respectively. In contrast, Agriculture
and Environment show smaller improvements of 2.07\%
and 1.63\%, respectively. This variation suggests that the benefits of selective historical matching are not uniform across forecasting tasks, even when the same retention ratio achieves the best performance. Nevertheless, Match25 consistently outperforms Match100 across all nine domains.

Furthermore, forecasting error does not decrease
monotonically as the matching ratio increases. For
example, Energy has a higher relative MSE at Match50
than at Match75, while Environment shows a slightly
higher error at Match75 than at Match100. This suggests
that retaining more pairs does not necessarily improve
forecasting performance. As the retention ratio increases,
newly included pairs become progressively less similar
in their numerical histories, potentially reducing the
effectiveness of difference supervision. Conversely,
overly strict filtering reduces the number of available
pairwise relationships. This observation further
highlights the importance of balancing pair quality
and supervision coverage.

Match75 also yields higher MSE than Match100 in Health and Security. One possible explanation lies in the global filtering strategy. We select up to five matches for each window but apply a common distance threshold to all candidate pairs. For windows with uncommon historical patterns, even their closest matches may exceed this threshold. These windows still contribute to the per-example residual loss but may lose pairwise supervision. Match100 retains such pairs, potentially providing additional supervision for these patterns.

However, Match25 achieves the lowest MSE in all three domains, suggesting that greater historical similarity can outweigh reduced supervision coverage. Future work could explore adaptive retention strategies that account for the distribution of historical distances within each window's candidate set, allowing the model to preserve informative pairs across diverse historical patterns.

Overall, these per-domain trends justify Match25 as a robust, tuning-free default: even when Economy or Traffic peaks at another ratio, Match25 remains second best and avoids the instability of overly strict or loose filtering.

\twocolumn[{
\begin{minipage}{\textwidth}
\centering
\captionsetup{position=top,skip=6pt}
\captionof{table}{Forecasting errors averaged over four horizons on nine Time-MMD domains.
Num.\ uses only numerical inputs. E2E jointly trains the numerical and text branches.
Improv.\ gives the relative error reduction of ReMaTS against the better baseline for each metric. \textcolor{red}{Red} indicates lower error and 
\textcolor{blue}{blue} indicates higher error.}
\label{tab:backbone_generalization}
\definecolor{gainred}{RGB}{255,95,95}
\definecolor{lossblue}{RGB}{105,115,255}
\def\gain#1#2{\cellcolor{gainred!#1}#2\%}
\def\loss#1#2{\cellcolor{lossblue!#1}#2\%}
\setlength{\tabcolsep}{4.0pt}
\setlength{\aboverulesep}{1.5pt}
\setlength{\belowrulesep}{1.5pt}
\renewcommand{\arraystretch}{0.98}
\resizebox{0.96\textwidth}{!}{%
\begin{tabular}{ll*{12}{c}}
\toprule
\multicolumn{2}{c}{\textbf{Backbone}}
& \multicolumn{2}{c}{\textbf{PatchTST}}
& \multicolumn{2}{c}{\textbf{DLinear}}
& \multicolumn{2}{c}{\textbf{Transformer}}
& \multicolumn{2}{c}{\textbf{FiLM}}
& \multicolumn{2}{c}{\textbf{Autoformer}}
& \multicolumn{2}{c}{\textbf{Informer}} \\
\cmidrule(lr){3-4}\cmidrule(lr){5-6}\cmidrule(lr){7-8}
\cmidrule(lr){9-10}\cmidrule(lr){11-12}\cmidrule(lr){13-14}
\textbf{Domain} & \textbf{Method}
& MSE$\downarrow$ & MAE$\downarrow$ & MSE$\downarrow$ & MAE$\downarrow$ & MSE$\downarrow$ & MAE$\downarrow$ & MSE$\downarrow$ & MAE$\downarrow$ & MSE$\downarrow$ & MAE$\downarrow$ & MSE$\downarrow$ & MAE$\downarrow$ \\
\midrule
\multirow{4}{*}{Agriculture} & Num. & 0.226 & 0.301 & 1.773 & 0.957 & 2.384 & 1.081 & 0.227 & 0.297 & 0.247 & 0.325 & 3.161 & 1.310 \\
 & E2E & 0.230 & 0.310 & 0.576 & 0.509 & 2.346 & 1.073 & 0.213 & 0.296 & 0.248 & 0.327 & 3.080 & 1.274 \\
 & \textbf{+ReMaTS} & 0.205 & 0.298 & 0.437 & 0.458 & 1.984 & 0.992 & 0.209 & 0.290 & 0.229 & 0.327 & 2.750 & 1.179 \\
\cmidrule(l){2-14}
 & \textbf{Improv.} & \gain{46}{9.3} & \gain{30}{1.0} & \gain{74}{24.2} & \gain{47}{10.1} & \gain{57}{15.4} & \gain{42}{7.5} & \gain{32}{2.1} & \gain{32}{2.0} & \gain{42}{7.3} & \loss{30}{-0.6} & \gain{48}{10.7} & \gain{42}{7.4} \\
\midrule
\multirow{4}{*}{Climate} & Num. & 1.205 & 0.897 & 1.135 & 0.848 & 0.988 & 0.788 & 1.197 & 0.895 & 1.160 & 0.873 & 1.006 & 0.792 \\
 & E2E & 1.204 & 0.897 & 1.012 & 0.791 & 0.983 & 0.782 & 1.183 & 0.887 & 1.181 & 0.880 & 1.007 & 0.788 \\
 & \textbf{+ReMaTS} & 1.204 & 0.898 & 1.122 & 0.843 & 0.971 & 0.767 & 1.181 & 0.885 & 1.134 & 0.862 & 1.002 & 0.782 \\
\cmidrule(l){2-14}
 & \textbf{Improv.} & 0.0\% & \loss{28}{-0.1} & \loss{71}{-10.8} & \loss{54}{-6.6} & \gain{30}{1.2} & \gain{32}{1.9} & \gain{28}{0.2} & \gain{28}{0.2} & \gain{32}{2.3} & \gain{30}{1.3} & \gain{29}{0.4} & \gain{29}{0.7} \\
\midrule
\multirow{4}{*}{Economy} & Num. & 0.212 & 0.366 & 0.789 & 0.688 & 0.765 & 0.730 & 0.214 & 0.365 & 0.223 & 0.375 & 1.028 & 0.853 \\
 & E2E & 0.208 & 0.359 & 0.328 & 0.457 & 0.810 & 0.750 & 0.209 & 0.360 & 0.223 & 0.374 & 0.905 & 0.790 \\
 & \textbf{+ReMaTS} & 0.204 & 0.358 & 0.287 & 0.428 & 0.721 & 0.709 & 0.202 & 0.353 & 0.217 & 0.369 & 0.884 & 0.786 \\
\cmidrule(l){2-14}
 & \textbf{Improv.} & \gain{32}{1.9} & \gain{29}{0.3} & \gain{52}{12.4} & \gain{40}{6.4} & \gain{39}{5.8} & \gain{34}{2.9} & \gain{34}{3.3} & \gain{32}{2.1} & \gain{33}{2.6} & \gain{31}{1.5} & \gain{32}{2.3} & \gain{29}{0.5} \\
\midrule
\multirow{4}{*}{Energy} & Num. & 0.253 & 0.357 & 0.263 & 0.365 & 0.309 & 0.414 & 0.219 & 0.333 & 0.280 & 0.404 & 0.302 & 0.411 \\
 & E2E & 0.258 & 0.356 & 0.272 & 0.365 & 0.319 & 0.419 & 0.219 & 0.331 & 0.280 & 0.398 & 0.297 & 0.407 \\
 & \textbf{+ReMaTS} & 0.244 & 0.350 & 0.240 & 0.352 & 0.330 & 0.415 & 0.214 & 0.331 & 0.245 & 0.378 & 0.290 & 0.400 \\
\cmidrule(l){2-14}
 & \textbf{Improv.} & \gain{35}{3.6} & \gain{31}{1.7} & \gain{45}{8.7} & \gain{35}{3.6} & \loss{55}{-6.8} & \loss{29}{-0.2} & \gain{32}{2.3} & 0.0\% & \gain{52}{12.4} & \gain{38}{5.2} & \gain{33}{2.6} & \gain{31}{1.6} \\
\midrule
\multirow{4}{*}{Environment} & Num. & 0.321 & 0.401 & 0.518 & 0.608 & 0.365 & 0.472 & 0.320 & 0.391 & 0.360 & 0.459 & 0.397 & 0.502 \\
 & E2E & 0.320 & 0.408 & 0.466 & 0.576 & 0.361 & 0.470 & 0.324 & 0.410 & 0.358 & 0.457 & 0.398 & 0.502 \\
 & \textbf{+ReMaTS} & 0.313 & 0.395 & 0.394 & 0.503 & 0.353 & 0.466 & 0.320 & 0.390 & 0.353 & 0.447 & 0.388 & 0.497 \\
\cmidrule(l){2-14}
 & \textbf{Improv.} & \gain{32}{2.2} & \gain{31}{1.5} & \gain{57}{15.4} & \gain{52}{12.8} & \gain{32}{2.2} & \gain{30}{0.9} & \gain{28}{0.1} & \gain{28}{0.1} & \gain{31}{1.6} & \gain{32}{2.3} & \gain{32}{2.3} & \gain{30}{1.0} \\
\midrule
\multirow{4}{*}{Health} & Num. & 1.457 & 0.790 & 1.264 & 0.802 & 1.111 & 0.744 & 1.192 & 0.761 & 1.614 & 0.969 & 1.172 & 0.762 \\
 & E2E & 1.430 & 0.775 & 1.586 & 0.949 & 1.133 & 0.757 & 1.231 & 0.773 & 1.636 & 0.975 & 1.162 & 0.756 \\
 & \textbf{+ReMaTS} & 1.369 & 0.779 & 1.146 & 0.754 & 1.035 & 0.714 & 1.117 & 0.737 & 1.505 & 0.926 & 1.105 & 0.730 \\
\cmidrule(l){2-14}
 & \textbf{Improv.} & \gain{36}{4.3} & \loss{30}{-0.5} & \gain{46}{9.4} & \gain{39}{6.0} & \gain{41}{6.8} & \gain{36}{4.0} & \gain{40}{6.3} & \gain{34}{3.2} & \gain{41}{6.8} & \gain{36}{4.4} & \gain{37}{4.9} & \gain{34}{3.3} \\
\midrule
\multirow{4}{*}{Security} & Num. & 71.684 & 4.134 & 95.105 & 5.736 & 88.462 & 5.539 & 78.138 & 4.505 & 76.334 & 4.182 & 89.977 & 5.665 \\
 & E2E & 71.612 & 4.128 & 89.365 & 5.325 & 88.637 & 5.551 & 77.708 & 4.481 & 77.071 & 4.225 & 90.172 & 5.681 \\
 & \textbf{+ReMaTS} & 71.055 & 4.120 & 88.622 & 5.416 & 86.490 & 5.387 & 74.894 & 4.158 & 74.575 & 4.100 & 87.381 & 5.439 \\
\cmidrule(l){2-14}
 & \textbf{Improv.} & \gain{30}{0.8} & \gain{28}{0.2} & \gain{30}{0.8} & \loss{35}{-1.7} & \gain{32}{2.2} & \gain{33}{2.7} & \gain{35}{3.6} & \gain{42}{7.2} & \gain{32}{2.3} & \gain{32}{2.0} & \gain{34}{2.9} & \gain{36}{4.0} \\
\midrule
\multirow{4}{*}{SocialGood} & Num. & 0.947 & 0.477 & 0.897 & 0.513 & 0.766 & 0.413 & 0.990 & 0.453 & 1.035 & 0.547 & 0.778 & 0.418 \\
 & E2E & 0.949 & 0.484 & 0.886 & 0.502 & 0.763 & 0.403 & 0.990 & 0.453 & 1.052 & 0.542 & 0.779 & 0.402 \\
 & \textbf{+ReMaTS} & 0.922 & 0.450 & 0.856 & 0.494 & 0.744 & 0.399 & 0.975 & 0.445 & 0.991 & 0.516 & 0.741 & 0.389 \\
\cmidrule(l){2-14}
 & \textbf{Improv.} & \gain{34}{2.6} & \gain{39}{5.7} & \gain{34}{3.4} & \gain{31}{1.6} & \gain{33}{2.5} & \gain{30}{1.0} & \gain{31}{1.5} & \gain{31}{1.8} & \gain{36}{4.2} & \gain{37}{4.9} & \gain{37}{4.7} & \gain{34}{3.2} \\
\midrule
\multirow{4}{*}{Traffic} & Num. & 0.177 & 0.231 & 0.511 & 0.558 & 0.180 & 0.316 & 0.234 & 0.308 & 0.216 & 0.315 & 0.190 & 0.342 \\
 & E2E & 0.183 & 0.235 & 0.284 & 0.408 & 0.180 & 0.319 & 0.235 & 0.311 & 0.208 & 0.309 & 0.210 & 0.374 \\
 & \textbf{+ReMaTS} & 0.174 & 0.228 & 0.266 & 0.386 & 0.173 & 0.303 & 0.234 & 0.308 & 0.201 & 0.299 & 0.180 & 0.323 \\
\cmidrule(l){2-14}
 & \textbf{Improv.} & \gain{31}{1.7} & \gain{30}{1.3} & \gain{41}{6.7} & \gain{39}{5.6} & \gain{35}{3.9} & \gain{36}{4.1} & \loss{29}{-0.3} & \gain{28}{0.1} & \gain{34}{3.1} & \gain{34}{3.0} & \gain{39}{5.6} & \gain{39}{5.6} \\
\bottomrule
\end{tabular}%
}
\par\vspace{\dbltextfloatsep}
\end{minipage}
}]

\subsection{Generalization Across Backbones}
\label{sec:backbone_generalization}

To test whether the gains from ReMaTS depend on iTransformer,
we replace it with six alternative numerical backbones, namely
PatchTST~\citep{patchtst}, DLinear~\citep{dlinear},
Transformer~\citep{transformer}, FiLM~\citep{film},
Autoformer~\citep{autoformer}, and Informer~\citep{informer}.
For each backbone, we compare ReMaTS with numerical-only forecasting
and end-to-end multimodal training across all nine Time-MMD domains.

Table~\ref{tab:backbone_generalization} shows that ReMaTS reduces
MSE in 50 of 54 backbone--domain combinations and MAE in 47 of 54
relative to the better baseline for each metric. With Informer, ReMaTS reduces both MSE and MAE across all nine domains.

For a given backbone, the magnitude and direction of the effect can vary across domains. On Agriculture, ReMaTS
reduces MSE by 24.2\% with DLinear and 15.4\% with Transformer.
On Environment, it reduces MSE and MAE by 15.4\% and 12.8\%, respectively, with DLinear.
On Health, ReMaTS lowers MSE by 6.8\% and MAE by 4.4\%
compared with numerical-only Autoformer. 

Overall, each of the six backbones benefits from ReMaTS in most domains. This consistent pattern across backbones suggests that the gains from residual learning with history-matched difference supervision extend well beyond iTransformer to a wide range of other forecasting architectures.

\end{document}